\makeatletter\@ifundefined{pdfvariable}{\@ifundefined{pdfsuppressptexinfo}{}{\pdfsuppressptexinfo=-1\relax}}{\pdfvariable suppressoptionalinfo 15\relax}\makeatother\documentclass{article}
\usepackage[T1]{fontenc}
\usepackage[utf8]{inputenc}
\usepackage{ijcai26}
\usepackage{amsmath}
\usepackage{amsthm}
\usepackage{mathtools}
\usepackage{newtxtext}
\usepackage{newtxmath}
\usepackage{microtype}
\usepackage{xurl}
\usepackage[small]{caption}
\usepackage{subcaption}
\usepackage{graphicx}
\usepackage{booktabs}
\usepackage{multirow}
\usepackage[inline]{enumitem}
\usepackage{tcolorbox}
\usepackage{nicefrac}
\usepackage{siunitx}
\usepackage{xcolor}
\usepackage{pgfplots}
\pgfplotsset{compat=1.18}
\usetikzlibrary{positioning}
\usepgfplotslibrary{fillbetween}
\usetikzlibrary{patterns}
\usepackage{acronym}
\usepackage[hidelinks]{hyperref}
\hypersetup{
  pdftitle={Stochastic Constraint Sampling for Energy-Based Constraint Satisfaction Problems: A Two-Stage Analysis},
  pdfauthor={Nicolas Schuler, Vincenzo Scotti, Raffaela Mirandola}
}
\usepackage{algorithm}
\usepackage{algorithmic}
\usepackage[capitalize]{cleveref}

\acrodef{csp}[CSP]{Constraint Satisfaction Problem}
\acrodefplural{csp}[CSPs]{Constraint Satisfaction Problems}
\acrodef{ebm}[EBM]{Energy-Based Model}
\acrodefplural{ebm}[EBMs]{Energy-Based Models}
\acrodef{mcmc}[MCMC]{Markov Chain Monte Carlo}
\acrodef{mc}[MC]{Markov Chain}
\acrodefplural{mc}[MCs]{Markov Chains}
\acrodef{sat}[SAT]{Boolean Satisfiability}
\acrodef{scs}[SCS]{Stochastic Constraint Sampling}
\acrodef{tv}[TV]{Total Variation}

\newenvironment{infobox}[1]{%
  \begin{tcolorbox}[boxrule=.5pt,left=1mm,right=1mm,top=1mm,bottom=1mm]#1%
}{%
  \end{tcolorbox}%
}

\newtheorem{theorem}{Theorem}
\newtheorem{lemma}{Lemma}
\newtheorem{corollary}{Corollary}

\title{Stochastic Constraint Sampling for Energy-Based Constraint Satisfaction Problems:\\ A Two-Stage Analysis}

\author{
  Nicolas Schuler\and
  Vincenzo Scotti\And
  Raffaela Mirandola\\
  \affiliations
  KASTEL, Karlsruhe Institute of Technology\\
  \emails
  nicolas.schuler@kit.edu,
  vincenzo.scotti@kit.edu,
  raffaela.mirandola@kit.edu
}

\begin{document}

\maketitle

\begin{abstract}
Constraint Satisfaction Problems (CSPs) can be formulated as discrete Energy-Based Models whose energy equals the number of violated constraints.
Under this view, Markov Chain Monte Carlo methods such as single-site Gibbs sampling explore assignments with progressively fewer violations.
Exact updates check every incident constraint across all candidate values.
We introduce Stochastic Constraint Sampling (SCS), a plug-in strategy that estimates local violation counts from a minibatch of incident constraints via a Horvitz--Thompson estimator.
Substituting this estimate into the Gibbs softmax biases the transition kernel, which we analyze in two stages.
First, Bernstein concentration and softmax stability yield an explicit one-step conditional distortion bound.
Second, we lift this local control to a stationary Wasserstein bias certificate under a computable Dobrushin-type contractivity proxy and derive an explicit sample-size scaling law in inverse temperature.
We evaluate SCS in a controlled study against exact Gibbs sampling and six schedule ablations across four CSP benchmarks (phase-transition 3-Boolean Satisfiability, planted 3-coloring, Sudoku, and a pairwise non-attack $n$-Queens testbed) plus five-instance robustness checks.
Shifting exact updates to late, high-$\beta$ sweeps reduces constraint checks by $6\%$--$79\%$ while maintaining quality parity with exact Gibbs, whereas constant-minibatch and front-loaded schedules degrade sharply.
\end{abstract}

\section{Introduction}
\label{sec:intro}

\acp{csp} consist of variables $X$ over finite domains $D$ and constraints $C$ that define allowable assignments~\cite[Chapter~6]{DBLP:books/aw/RN2020}.
A probabilistic formulation casts any \ac{csp} as a discrete \ac{ebm}~\cite{LeCun2006EBM}, setting assignment energy equal to the count of violated constraints.
Single-site Gibbs sampling and simulated annealing~\cite{geman,levinpereswilmer2017} then provide standard \ac{mcmc} tools to explore low-energy configurations.

Exact Gibbs updates, however, face a local evaluation bottleneck on high-degree \acp{csp}.
Updating variable $X_i$ requires checking every incident constraint in $C_i$ for each candidate value $d \in D_i$, which costs $O(\Delta_i |D_i|)$ predicate evaluations whenever variable degree $\Delta_i = |C_i|$ is large.
We introduce \ac{scs}, a direct plug-in alternative that estimates local violation counts on a minibatch of $k \ll \Delta_i$ incident constraints via a Horvitz--Thompson estimator~\cite{horvitz-thompson}.
This subsampling lowers per-update oracle cost from $O(\Delta_i |D_i|)$ to $O(k |D_i|)$.
Because the Gibbs conditional passes local energies through an exponential softmax, even an unbiased energy estimate produces a \emph{biased} transition kernel whose distortion grows with inverse temperature $\beta$.

Rather than building a standalone combinatorial solver to compete with specialized search or propagation engines, we provide a bias analysis and diagnostic toolkit for uncorrected minibatched Gibbs kernels on violation-count \acp{ebm}.
Concretely, we make four contributions:
\begin{enumerate}[label=(\roman*),leftmargin=*]
  \item \textbf{Method (\Cref{sec:scs}):} We formulate \ac{scs}, a direct Horvitz--Thompson minibatched Gibbs update for discrete violation-count \acp{ebm}.
  \item \textbf{Two-stage bias theory (\Cref{sec:twostageanalysis}):} We bound worst-case one-step conditional distortion via Bernstein concentration and softmax stability. Under a computable Dobrushin proxy $\bar{\alpha}(\beta) < 1$, we lift this control to a stationary normalized-Wasserstein bias certificate. The resulting closed-form scaling law exhibits quadratic $O(\beta^2)$ sample-size growth in the variance-dominated regime.
  \item \textbf{Diagnostics and adaptive scheduling (\Cref{sec:diagnosticsandscheduling}):} Global contractivity $\bar{\alpha}(\beta) < 1$ holds only at high temperatures, so we separate certified contraction (Regime~I) from non-contractive operation (Regime~II). We pair this boundary with an empirical one-step fidelity diagnostic $\varepsilon_{\mathrm{loc}}$ and a single-switch bang--bang schedule that reserves exact updates for late, high-$\beta$ sweeps.
  \item \textbf{Controlled empirical validation (\Cref{sec:experiments}):} We test our predictions across four CSP benchmark families, six schedule ablations, and five-instance robustness checks. Constant-minibatch and front-loaded schedules degrade sharply at high $\beta$, even when matched to \ac{scs}'s average batch size. By contrast, late-exact scheduling maintains quality parity with exact Gibbs and cuts constraint checks by $6\%$--$79\%$ depending on domain redundancy and $\beta_{\max}$.
\end{enumerate}
\Cref{sec:relatedwork} reviews related work on minibatched sampling, Markov-chain perturbation theory, and combinatorial search, and \Cref{sec:preliminaries} formalizes the \ac{ebm} setup.
\Cref{sec:discussionandlimitations} then examines practical trade-offs (including CPU wall-clock overheads) and limitations before \Cref{sec:conclusion} concludes.

\section{Related Work}
\label{sec:relatedwork}

\paragraph{Minibatched Gibbs in graphical models.}
Prior work on subsampling factors in high-degree graphical models focuses largely on preserving exact stationarity.
\emph{Minibatch Gibbs}~\cite{desa2018} subsamples adjacent factors and applies Metropolis--Hastings corrections or variance-controlled schemes for unbiased or bias-controlled transitions.
\emph{Poisson minibatching}~\cite{zhang2019} instead introduces Poisson auxiliary variables to obtain unbiased marginal transitions without accept/reject steps.
In contrast, \ac{scs} analyzes the simpler uncorrected plug-in kernel that inserts a Horvitz--Thompson violation estimate directly into the discrete Gibbs softmax with no extra latent state.
We focus on explicit local distortion bounds, computable contraction certificates, and temperature-aware schedules; benchmarking directly against unbiased minibatch samplers remains important future work.

\paragraph{Perturbation theory for approximate Markov chains.}
Our theory builds on perturbation bounds for Markov chains with approximate kernels~\cite{Mitrophanov_2005,alquier2016_noisy,rudolf} and Dobrushin contraction methods for Gibbs measures~\cite{dobrushin,hayes2006,dyer2,domke,rebeschini}.
General perturbation results assume abstract uniform ergodicity or Wasserstein contraction rates.
We instantiate contraction for single-site violation-count Gibbs dynamics using directly computable pairwise constraint overlaps $B_{i,j}$ to derive explicit minibatch scaling laws from combinatorial structure.

\paragraph{CSP/SAT sampling and combinatorial local search.}
Outside Gibbs dynamics, hashing-based samplers such as \emph{UniGen}~\cite{chakraborty2013_unigen} target near-uniform generation over satisfying assignments.
Solver-augmented samplers such as \emph{MC-SAT}~\cite{poon2006_mcsat} combine slice sampling with satisfiability solvers to handle deterministic constraints.
For pure optimization and satisfiability, specialized heuristics such as \emph{Min-Conflicts}~\cite{minton1992_minconflicts} and \emph{WalkSAT}~\cite{selman1994_walksat} exploit conflict lists and greedy repair rather than sampling from a Boltzmann distribution.
\ac{scs} targets a distinct problem: reducing constraint-evaluation cost inside single-site Gibbs kernels for the violation-count Gibbs measure $\pi_\beta$.

\section{Preliminaries}
\label{sec:preliminaries}

We cast a \ac{csp} as a discrete \ac{ebm}~\cite{LeCun2006EBM}.
Let $X = (X_1, \dots, X_n)$ denote mutable variables over finite domains $D_i$, with maximum domain size $q_{\max} \coloneq \max_i |D_i|$; fixed clues (such as Sudoku givens) act as constant boundary conditions.
The \ac{csp} comprises unweighted constraints $C = \{c_1, \dots, c_m\}$, each adding one unit of energy when violated:
\begin{equation}
\label{eq:energy}
E(x) = \sum_{c \in C} \mathbf{1}\bigl(c \text{ violated by } x\bigr),
\qquad x \in \prod_{i=1}^n D_i.
\end{equation}
For inverse temperature $\beta \in (0, \infty)$, the target Gibbs distribution is
\begin{equation}
\label{eq:gibbs_pi}
\pi_\beta(x) \propto \exp\bigl(-\beta E(x)\bigr).
\end{equation}
Since $E(x)$ is finite for every assignment, $\pi_\beta$ has full support on $\prod_i D_i$.
Random-scan single-site Gibbs updates are therefore irreducible and aperiodic, with $\pi_\beta$ as their unique stationary distribution~\cite{geyer1998markov,levinpereswilmer2017}.
One can sample from $\pi_\beta$ at fixed $\beta$ or anneal by increasing $\beta$ across sweeps to concentrate mass on low-violation assignments.

Each site $i$ has incident constraints $C_i \coloneq \{c \in C : i \in \mathrm{scope}(c)\}$, variable degree $\Delta_i \coloneq |C_i|$, and global maximum degree $\Delta_{\max} \coloneq \max_i \Delta_i$.
Given candidate value $d \in D_i$ and context $x_{-i}$ on all other variables, the exact local energy is
\begin{equation}
\label{eq:local_energy}
E_i(d; x_{-i}) \coloneq \sum_{c \in C_i} \mathbf{1}\bigl(c \text{ violated by } (x_{-i}, d)\bigr),
\end{equation}
and the exact single-site Gibbs conditional is
\begin{equation}
\label{eq:gibbs_conditional}
P_i(X_i = d \mid x_{-i}; \beta) \propto \exp\bigl(-\beta E_i(d; x_{-i})\bigr).
\end{equation}
Let $K_i(x, \cdot)$ denote the transition kernel that leaves $x_{-i}$ unchanged and resamples coordinate $i$ from $P_i(\cdot \mid x_{-i}; \beta)$.
The exact random-scan Gibbs kernel is the uniform mixture
\begin{equation}
\label{eq:exact_kernel}
K \coloneq \frac{1}{n} \sum_{i=1}^n K_i.
\end{equation}
\Cref{sec:twostageanalysis} analyzes this random-scan kernel at fixed $\beta$.
In contrast, our empirical implementation (\Cref{alg:energybasedcsp}) runs random-permutation sweeps that visit every variable once per sweep in a fresh random order using the same single-site conditional~\eqref{eq:gibbs_conditional}.

\begin{algorithm}[t]
  \caption{Annealed single-site Gibbs sampling for \acp{csp} (random-permutation sweeps)}
  \label{alg:energybasedcsp}
  \textbf{Input}: Inverse-temperature schedule $\beta(t)$; number of sweeps $T$\\
  \textbf{Output}: Final low-violation assignment $x$
  \begin{algorithmic}[1]
    \STATE Initialize $x$ uniformly at random in $\prod_{i=1}^n D_i$ (respecting fixed clues if present).
    \FOR{$r \in \{0, \dots, T-1\}$}
      \STATE $t \gets r / (T - 1)$ (or $1$ if $T=1$); $\beta \gets \beta(t)$.
      \STATE Draw a uniform random permutation $\Psi$ of mutable sites.
      \FOR{$i \in \Psi$}
        \STATE Update $x_i$ from context $x_{-i}$ at inverse temperature $\beta$ (\Cref{alg:exactupdate} or \Cref{alg:scsupdate}).
      \ENDFOR
    \ENDFOR
    \RETURN $x$
  \end{algorithmic}
\end{algorithm}

\begin{algorithm}[t]
  \caption{Exact single-site Gibbs update at inverse temperature $\beta$}
  \label{alg:exactupdate}
  \textbf{Input}: Site $i$; context $x_{-i}$; inverse temperature $\beta$\\
  \textbf{Output}: Sampled site value $x_i$
  \begin{algorithmic}[1]
    \FOR{$d \in D_i$}
      \STATE Compute $E_i(d; x_{-i})$ via~\eqref{eq:local_energy}.
    \ENDFOR
    \STATE Sample $x_i \sim P_i(\cdot \mid x_{-i}; \beta)$ via~\eqref{eq:gibbs_conditional}.
    \RETURN $x_i$
  \end{algorithmic}
\end{algorithm}

Evaluating $E_i(d; x_{-i})$ across all $d \in D_i$ (\Cref{alg:exactupdate}) checks every constraint in $C_i$.
Each predicate evaluation $c(x_{\mathrm{scope}(c)}) \in \{0, 1\}$ counts as one \emph{constraint check}.
An exact site update therefore costs $O(\Delta_i |D_i|)$ checks (or $O(\Delta_i)$ for value-expanded encodings where each constraint applies to a single value), motivating subsampling at large $\Delta_i$.

\section{Stochastic Constraint Sampling}
\label{sec:scs}

\ac{scs} lowers the oracle cost of single-site Gibbs updates by estimating local violation counts from a minibatch of incident constraints.
For any site $i$ with $\Delta_i \ge 1$, we draw a uniform minibatch tuple (multiset) $S_k = (c^{(1)}, \dots, c^{(k)})$ of size $k \ge 1$ from $C_i$, requiring $k \le \Delta_i$ when sampling without replacement; isolated sites ($\Delta_i = 0$) are sampled uniformly (\Cref{app:remarks}).
For each candidate $d \in D_i$, the Horvitz--Thompson estimator~\cite{horvitz-thompson} of the local energy is
\begin{equation}
\label{eq:scs_estimator}
\widetilde{E}_i^k(d; x_{-i}) \coloneq \frac{\Delta_i}{k} \sum_{r=1}^k \mathbf{1}\bigl(c^{(r)} \text{ violated by } (x_{-i}, d)\bigr).
\end{equation}
Under uniform sampling (with or without replacement), this estimator is unbiased for the true violation count:
\begin{equation}
\label{eq:unbiased_est}
\mathbb{E}_{S_k}\bigl[\widetilde{E}_i^k(d; x_{-i})\bigr] = E_i(d; x_{-i}).
\end{equation}
Per-update evaluation cost drops from $O(\Delta_i |D_i|)$ to $O(k |D_i|)$, cutting checks substantially whenever $k \ll \Delta_i$.

Although $\widetilde{E}_i^k$ is unbiased for local energies, substituting it into the nonlinear Gibbs softmax produces a random conditional distribution
\begin{equation}
\label{eq:tildeP_cond}
\widetilde{P}_{i, S_k}(X_i = d \mid x_{-i}; \beta) \propto \exp\bigl(-\beta \widetilde{E}_i^k(d; x_{-i})\bigr)
\end{equation}
whose expectation over $S_k$ is generally biased relative to $P_i(\cdot \mid x_{-i}; \beta)$.
At fixed $\beta$, drawing a fresh independent minibatch $S_k$ at every update induces a time-homogeneous Markov chain with \emph{integrated} single-site conditional
\begin{equation}
\label{eq:integrated_cond}
\widetilde{P}_i(\cdot \mid x_{-i}; \beta) \coloneq \mathbb{E}_{S_k}\bigl[\widetilde{P}_{i, S_k}(\cdot \mid x_{-i}; \beta)\bigr].
\end{equation}
Let $\widetilde{K}_i(x, \cdot)$ resample site $i$ from $\widetilde{P}_i(\cdot \mid x_{-i}; \beta)$ while holding $x_{-i}$ fixed; the random-scan transition kernel is then
\begin{equation}
\label{eq:scs_kernel}
\widetilde{K} \coloneq \frac{1}{n} \sum_{i=1}^n \widetilde{K}_i.
\end{equation}
\Cref{alg:scsupdate} summarizes the single-site \ac{scs} update.
Following our implementation, \Cref{alg:scsupdate} shares a single minibatch $S_k$ across all candidates $d \in D_i$; our theoretical concentration analysis below relies on a union bound over $D_i$ and therefore holds identically for both shared and per-candidate minibatches.

\begin{algorithm}[t]
  \caption{Single-site \ac{scs} update at inverse temperature $\beta$}
  \label{alg:scsupdate}
  \textbf{Input}: Site $i$; context $x_{-i}$; inverse temperature $\beta$; minibatch size $k \in \{1, \dots, \Delta_i\}$\\
  \textbf{Output}: Sampled site value $x_i$
  \begin{algorithmic}[1]
    \STATE Sample minibatch $S_k = (c^{(1)}, \dots, c^{(k)})$ uniformly from $C_i$.
    \FOR{$d \in D_i$}
      \STATE Compute $\widetilde{E}_i^k(d; x_{-i})$ via~\eqref{eq:scs_estimator} using $S_k$.
    \ENDFOR
    \STATE Sample $x_i \sim \widetilde{P}_{i, S_k}(\cdot \mid x_{-i}; \beta)$ via~\eqref{eq:tildeP_cond}.
    \RETURN $x_i$
  \end{algorithmic}
\end{algorithm}

\section{Two-Stage Analysis}
\label{sec:twostageanalysis}

To understand when \ac{scs} remains close to exact Gibbs sampling, we decompose the approximation error into two stages: (i)~how far a single stochastic update deviates from the exact one-site conditional (\Cref{sec:stageone}), and (ii)~when this local distortion implies a bounded stationary bias (\Cref{sec:stagetwo}).
Throughout this section, we fix $\beta \in (0, \infty)$ and analyze i.i.d.\ sampling with replacement ($S_k \sim \mathrm{Unif}(C_i)^k$); without-replacement sampling yields tighter finite-population variance (\Cref{app:proofs}).
Full proofs and distance definitions appear in \Cref{app:definitions,app:proofs}.

\subsection{Local Distortion of One-Step Conditional}
\label{sec:stageone}

Assume $C \neq \emptyset$ ($\Delta_{\max} \ge 1$); fix any non-isolated site $i$ ($\Delta_i \ge 1$) and context $x_{-i}$, and abbreviate $E_i(d) \equiv E_i(d; x_{-i})$ and $\widetilde{E}_i^k(d) \equiv \widetilde{E}_i^k(d; x_{-i})$.
Given an error threshold $u > 0$ on local energies, define the good event
\begin{equation}
\label{eq:good_event}
\mathcal{G}_i(u; x_{-i}) \coloneq \left\{\max_{d \in D_i} \left|\widetilde{E}_i^k(d) - E_i(d)\right| \le u\right\}.
\end{equation}
Let the incident violation rate for candidate $d \in D_i$ be
\begin{equation}
\label{eq:violation_rate}
p_i(d; x_{-i}) \coloneq \frac{1}{\Delta_i} \sum_{c \in C_i} \mathbf{1}\bigl(c \text{ violated by } (x_{-i}, d)\bigr).
\end{equation}
For $c \sim \mathrm{Unif}(C_i)$, the violation indicator is a Bernoulli random variable with mean $p_i(d; x_{-i})$ and variance $p_i(d; x_{-i})\bigl(1 - p_i(d; x_{-i})\bigr)$.
We define the state-dependent incident variance proxy $\sigma_i^2(x_{-i})$ and its worst-case envelope $\sigma_{\max}^2$ as
\begin{align}
\label{eq:sigma_proxies}
\sigma_i^2(x_{-i}) &\coloneq \max_{d \in D_i} p_i(d; x_{-i})\bigl(1 - p_i(d; x_{-i})\bigr), \\
\sigma_{\max}^2 &\coloneq \max_{i : \Delta_i \ge 1} \sup_{x_{-i}} \sigma_i^2(x_{-i}) \le \frac{1}{4}.
\end{align}

\begin{lemma}[Uniform Incident Concentration]
\label{lem:bernstein}
For any site $i$ with $\Delta_i \ge 1$, context $x_{-i}$, minibatch size $k \ge 1$ drawn i.i.d.\ uniformly from $C_i$, and threshold $u > 0$,
\begin{equation}
\label{eq:bernstein}
\begin{split}
  &\mathbb{P}\!\left(\max_{d \in D_i} \left|\widetilde{E}_i^k(d) - E_i(d)\right| \ge u\right) \\
  &\qquad \le 2 |D_i| \exp\!\left[-\frac{k (u / \Delta_i)^2}{2 \sigma_i^2(x_{-i}) + \frac{2}{3}(u / \Delta_i)}\right] \\
  &\qquad \le 2 q_{\max} \exp\!\left[-\frac{k (u / \Delta_{\max})^2}{2 \sigma_{\max}^2 + \frac{2}{3}(u / \Delta_{\max})}\right].
\end{split}
\end{equation}
\end{lemma}

The first inequality follows directly from Bernstein's inequality for bounded i.i.d.\ Bernoulli summands combined with a union bound over $d \in D_i$~\cite{boucheron}; the second uses $|D_i| \le q_{\max}$, $\sigma_i^2(x_{-i}) \le \sigma_{\max}^2$, and the monotonicity of $z \mapsto z^2 / (2\sigma^2 + \frac{2}{3}z)$ for $z = u/\Delta_i \ge u/\Delta_{\max} > 0$.
Larger minibatches $k$ and smaller incident variance (higher local redundancy, where $p_i$ stays near $0$ or $1$) tighten concentration.
We denote the state-dependent failure bound by
\begin{equation}
\label{eq:delta_i}
\delta_i(u, k; x_{-i}) \coloneq 2 |D_i| \exp\!\left[-\frac{k (u / \Delta_i)^2}{2 \sigma_i^2(x_{-i}) + \frac{2}{3}(u / \Delta_i)}\right],
\end{equation}
and its worst-case envelope by
\begin{equation}
\label{eq:delta_max}
\begin{split}
  \delta(u, k) &\coloneq \max_{i : \Delta_i \ge 1} \sup_{x_{-i}} \delta_i(u, k; x_{-i}) \\
  &\le 2 q_{\max} \exp\!\left[-\frac{k (u / \Delta_{\max})^2}{2 \sigma_{\max}^2 + \frac{2}{3}(u / \Delta_{\max})}\right].
\end{split}
\end{equation}

Next, we translate uniform local energy accuracy into a \ac{tv} bound on the stochastic Gibbs conditional.

\begin{lemma}[Softmax Stability]
\label{lem:softmax_stability}
For any finite domain $D_i$, energy functions $E, \widetilde{E} : D_i \to \mathbb{R}$, $\beta \ge 0$, and $u \ge 0$, if $|\widetilde{E}(d) - E(d)| \le u$ for all $d \in D_i$, then the induced Gibbs distributions $P(d) \propto e^{-\beta E(d)}$ and $\widetilde{P}(d) \propto e^{-\beta \widetilde{E}(d)}$ satisfy $\|\widetilde{P} - P\|_{\mathrm{TV}} \le \tanh(\beta u)$.
In particular, on $\mathcal{G}_i(u; x_{-i})$,
\begin{equation}
\label{eq:softmax_tv}
\left\|\widetilde{P}_{i, S_k}(\cdot \mid x_{-i}; \beta) - P_i(\cdot \mid x_{-i}; \beta)\right\|_{\mathrm{TV}} \le \tanh(\beta u).
\end{equation}
\end{lemma}

\Cref{app:proofs} gives a self-contained elementary proof of \Cref{lem:softmax_stability}.
By convexity of \ac{tv} distance and Jensen's inequality,
\begin{equation}
\label{eq:jensen_followup}
\begin{split}
  &\left\|\widetilde{P}_i(\cdot \mid x_{-i}; \beta) - P_i(\cdot \mid x_{-i}; \beta)\right\|_{\mathrm{TV}} \\
  &\qquad \le \mathbb{E}_{S_k}\!\left[\left\|\widetilde{P}_{i, S_k}(\cdot \mid x_{-i}; \beta) - P_i(\cdot \mid x_{-i}; \beta)\right\|_{\mathrm{TV}}\right].
\end{split}
\end{equation}
We split this expectation over $\mathcal{G}_i(u; x_{-i})$, where \Cref{lem:softmax_stability} applies, and its complement $\mathcal{G}_i(u; x_{-i})^c$, where $\|\cdot\|_{\mathrm{TV}} \le 1$ and $\mathbb{P}(\mathcal{G}_i^c) \le \delta_i(u, k; x_{-i})$ by \Cref{lem:bernstein}.
Taking the worst case over $x$ and $i$ (isolated sites with $\Delta_i = 0$ satisfy $\|\widetilde{P}_i - P_i\|_{\mathrm{TV}} = 0$) yields the \emph{one-step single-site distortion bound}:
\begin{equation}
\label{eq:global_tv_bound}
\begin{split}
  \sup_x \max_{i \in \{1,\dots,n\}}
  &\left\|\widetilde{P}_i(\cdot \mid x_{-i}; \beta) - P_i(\cdot \mid x_{-i}; \beta)\right\|_{\mathrm{TV}} \\
  &\qquad \le \tanh(\beta u) + \delta(u, k).
\end{split}
\end{equation}
By convexity of \ac{tv} over mixtures, the same right-hand side also bounds $\sup_x \|\widetilde{K}(x, \cdot) - K(x, \cdot)\|_{\mathrm{TV}}$.

\begin{infobox}
\textbf{Stage 1 Takeaway.}
One-step conditional distortion decreases with minibatch size $k$ and increases with inverse temperature $\beta$.
Bound~\eqref{eq:global_tv_bound} holds unconditionally at all $\beta$, even when global contraction fails.
\end{infobox}

\subsection{Stationary Bias under Contractivity}
\label{sec:stagetwo}

To control how one-step distortion accumulates into stationary bias, we use a Dobrushin contractivity argument in the normalized Hamming--Wasserstein metric $\mathcal{W}(\mu, \nu) \coloneq \frac{1}{n} W_1(\mu, \nu)$ (\Cref{app:definitions}).
For each pair of distinct variables $i \neq j$, define their constraint overlap count
\begin{equation}
\label{eq:Bij_def}
B_{i, j} \coloneq \bigl|\{c \in C : \{i, j\} \subseteq \mathrm{scope}(c)\}\bigr|.
\end{equation}
Changing only variable $X_j$ can alter each shared constraint indicator by at most $1$, so for any configurations $x, x'$ with $x_{-j} = x'_{-j}$,
\begin{equation}
\label{eq:BiJ_energy_change}
\max_{d \in D_i} \left|E_i(d; x_{-i}) - E_i(d; x'_{-i})\right| \le B_{i, j}.
\end{equation}
Define the Dobrushin influence coefficient
\begin{equation}
\label{eq:dobrushin_cij}
c_{ij} \coloneq \sup_{x, x' : x_{-j} = x'_{-j}} \left\|P_i(\cdot \mid x_{-i}; \beta) - P_i(\cdot \mid x'_{-i}; \beta)\right\|_{\mathrm{TV}}.
\end{equation}
Applying \Cref{lem:softmax_stability} with~\eqref{eq:BiJ_energy_change} yields
\begin{equation}
\label{eq:cij_bound}
c_{ij} \le \tanh(\beta B_{i, j}).
\end{equation}
We therefore introduce the computable global stability proxy
\begin{equation}
\label{eq:alpha_bar}
\bar{\alpha}(\beta) \coloneq \max_i \sum_{j \neq i} \tanh(\beta B_{i, j}).
\end{equation}
By symmetry $B_{i, j} = B_{j, i}$, $\bar{\alpha}(\beta)$ simultaneously upper-bounds both the row sums $\max_i \sum_{j \neq i} c_{ij}$ and the column sums $\max_j \sum_{i \neq j} c_{ij}$.
In particular, when $\bar{\alpha}(\beta) < 1$, standard path-coupling arguments for random-scan Gibbs dynamics~\cite{dobrushin,hayes2006,dyer2,domke,levinpereswilmer2017} imply contraction in $\mathcal{W}$: for all probability measures $\mu, \nu$ on $\prod_i D_i$,
\begin{equation}
\label{eq:contract}
\mathcal{W}(\mu K, \nu K) \le \rho\,\mathcal{W}(\mu, \nu),
\qquad \rho \coloneq 1 - \frac{1 - \bar{\alpha}(\beta)}{n}.
\end{equation}
For finite $\beta$, both $K$ and $\widetilde{K}$ have strictly positive single-site conditionals, so they admit unique stationary distributions $\pi \equiv \pi_\beta$ and $\widetilde{\pi} \equiv \widetilde{\pi}_\beta$.

\begin{lemma}[Stationary Bias under Contraction]
\label{lem:perturbation}
If $\bar{\alpha}(\beta) < 1$, then the stationary distributions $\pi$ of $K$ and $\widetilde{\pi}$ of $\widetilde{K}$ satisfy
\begin{equation}
\label{eq:perturb_main}
\begin{split}
  \mathcal{W}(\pi, \widetilde{\pi})
  \le \frac{1}{1 - \bar{\alpha}(\beta)}
  \sup_x \max_{i \in \{1,\dots,n\}}
  &\bigl\|\widetilde{P}_i(\cdot \mid x_{-i}; \beta) \\
  &\quad - P_i(\cdot \mid x_{-i}; \beta)\bigr\|_{\mathrm{TV}}.
\end{split}
\end{equation}
\end{lemma}

Coupling $K(x, \cdot)$ and $\widetilde{K}(x, \cdot)$ on the same randomly chosen site $i$ (\Cref{app:proofs}) yields a factor $1/n$ in $\mathcal{W}(K(x,\cdot), \widetilde{K}(x,\cdot))$ that cancels $1 - \rho = (1 - \bar{\alpha}(\beta))/n$.
Enforcing global stationary bias $\mathcal{W}(\pi, \widetilde{\pi}) \le \varepsilon$ therefore reduces to meeting the per-step single-site distortion budget
\begin{equation}
\label{eq:budget}
\begin{split}
  &\sup_x \max_i \left\|\widetilde{P}_i(\cdot \mid x_{-i}; \beta) - P_i(\cdot \mid x_{-i}; \beta)\right\|_{\mathrm{TV}} \le \eta^*, \\
  &\qquad \eta^* \coloneq \varepsilon\bigl(1 - \bar{\alpha}(\beta)\bigr).
\end{split}
\end{equation}

\begin{theorem}[Two-Stage Stationary Bias Criterion]
\label{thm:main}
Assume $\bar{\alpha}(\beta) < 1$ and let $\varepsilon > 0$.
If there exists $u^* > 0$ such that
\begin{equation}
\label{eq:two_condition}
\tanh(\beta u^*) + \delta(u^*, k) \le \eta^* \coloneq \varepsilon\bigl(1 - \bar{\alpha}(\beta)\bigr),
\end{equation}
then the stationary bias satisfies $\mathcal{W}(\pi, \widetilde{\pi}) \le \varepsilon$.
\end{theorem}

\begin{proof}
Combining~\eqref{eq:global_tv_bound} with~\eqref{eq:two_condition} yields~\eqref{eq:budget}, and \Cref{lem:perturbation} immediately implies $\mathcal{W}(\pi, \widetilde{\pi}) \le \eta^* / (1 - \bar{\alpha}(\beta)) = \varepsilon$.
\end{proof}

\begin{corollary}[Minibatch-Size Scaling Law]
\label{cor:beta_scaling}
Assume $\bar{\alpha}(\beta) < 1$ and $\varepsilon \in (0, 1)$, and set $\eta^* \coloneq \varepsilon(1 - \bar{\alpha}(\beta))$.
Choosing $u^* = \eta^* / (2\beta)$, any minibatch size satisfying
\begin{equation}
\label{eq:scaling_bound}
\begin{split}
k \ge &\left(
  \frac{8 \beta^2 \Delta_{\max}^2 \sigma_{\max}^2}{\varepsilon^2 (1 - \bar{\alpha}(\beta))^2}
  + \frac{4 \beta \Delta_{\max}}{3 \varepsilon (1 - \bar{\alpha}(\beta))}
\right) \\
&\qquad \times \log\!\left(\frac{4 q_{\max}}{\varepsilon (1 - \bar{\alpha}(\beta))}\right)
\end{split}
\end{equation}
guarantees $\mathcal{W}(\pi, \widetilde{\pi}) \le \varepsilon$.
\end{corollary}

The proof appears in \Cref{app:proofs}.
At a fixed contraction margin $1 - \bar{\alpha}(\beta)$, bound~\eqref{eq:scaling_bound} exhibits two regimes.
When Bernstein variance dominates ($u^*/\Delta_{\max} \le 3\sigma_{\max}^2$, the typical low-temperature, small-$u^*$ regime), sufficient batch size grows quadratically as $k = O\bigl(\beta^2 \Delta_{\max}^2 \sigma_{\max}^2 (\eta^*)^{-2} \log(q_{\max}/\eta^*)\bigr)$.
When variance is negligible ($u^*/\Delta_{\max} > 3\sigma_{\max}^2$), the second term dominates and scaling is linear in $\beta$ up to logarithmic factors.
As $\bar{\alpha}(\beta) \to 1^-$, the factor $(1 - \bar{\alpha}(\beta))^{-2}$ accelerates batch-size growth, creating a \emph{freezing bottleneck}: small minibatches suffice at high temperature, whereas high-$\beta$ updates demand nearly exact local energies.
Under capped without-replacement updates $k_i = \min(k, \Delta_i)$, reaching $k \ge \Delta_{\max}$ recovers exact Gibbs with $\mathcal{W}(\pi, \widetilde{\pi}) = 0$.

\begin{infobox}
\textbf{Stage 2 Takeaway.}
When $\bar{\alpha}(\beta) < 1$ (high-temperature Regime~I), \ac{scs} inherits the contractivity of exact Gibbs and yields explicit certificates on stationary bias.
Outside this regime ($\bar{\alpha}(\beta) \ge 1$), Stage~1 local diagnostics guide practical scheduling.
\end{infobox}

\section{Diagnostics and Scheduling}
\label{sec:diagnosticsandscheduling}

The two-stage analysis separates local estimation noise (\Cref{sec:stageone}) from global stability (\Cref{sec:stagetwo}).
Practical annealing schedules operate well beyond the high-temperature contraction threshold $\bar{\alpha}(\beta) < 1$, so we pair $\bar{\alpha}(\beta)$ with an empirical one-step fidelity diagnostic and a temperature-aware minibatch schedule.

\subsection{Benchmark Families and Regime Boundary}
\label{sec:benchmarks_regimes}

\begin{figure}[t]
  \centering
  \includegraphics[width=\columnwidth]{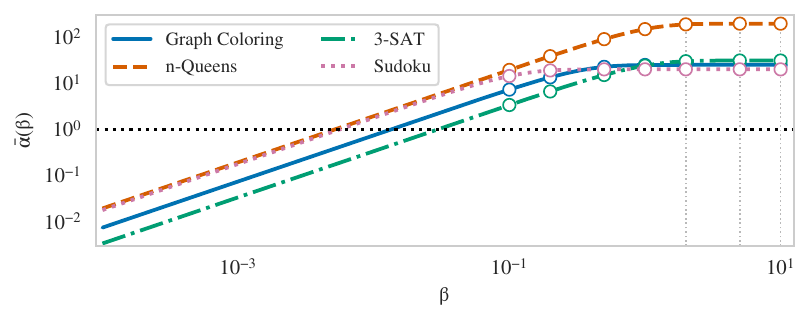}
  \caption{Global contractivity proxy $\bar{\alpha}(\beta)$ across the four static diagnostic instances in \Cref{tab:instance_diagnostics}. The horizontal dotted line marks the Dobrushin threshold $\bar{\alpha}(\beta)=1$, circle markers mark evaluated fixed-$\beta$ points in Regime~II, and vertical dotted lines mark high-$\beta$ annealing targets. All four encodings cross $\bar{\alpha}(\beta)=1$ well below $\beta=0.1$, confirming that practical annealing runs entirely in Regime~II.}
  \label{fig:alpha_bar}
\end{figure}

We evaluate four \ac{csp} families spanning sparse, low-redundancy to dense, high-redundancy constraint graphs (\Cref{app:domainencodings}).
These families are Graph Coloring (pairwise edge-color conflicts), Random 3-\ac{sat} (sparse 3-literal clauses), Sudoku (all-different peer constraints with clamped clues), and a pairwise non-attack $n$-Queens encoding ($O(L^3)$ row, column, and diagonal conflicts on an $L \times L$ board).
To keep computation tractable across experiments of differing granularity, \Cref{tab:instance_diagnostics} organizes three distinct instance sets.
Static $\bar{\alpha}(\beta)$ curves (\Cref{fig:alpha_bar}) use four medium-scale diagnostic instances.
Fixed-$\beta$ $\varepsilon_{\mathrm{loc}}$ sweeps ($30$ temperatures: $26$ Regime~I and $4$ Regime~II; \Cref{fig:eps_loc_scaling}) and sampling ablations use smaller instances.
Finally, all annealing, schedule-ablation, sensitivity, and multi-instance runs (\Cref{sec:experiments}) use harder pilot-calibrated instances.

\begin{table}[t]
  \centering
  \caption{Structural diagnostics across benchmark instances: constraint count $m$, maximum variable degree $\Delta_{\max}$, and signal density $\tau \coloneq s_{\max}/\Delta_{\max}$. Upper block: static $\bar{\alpha}(\beta)$ instances (\Cref{fig:alpha_bar}). Lower block: pilot-calibrated annealing instances (\Cref{sec:experiments}). Smaller fixed-$\beta$ $\varepsilon_{\mathrm{loc}}$ sweeps (\Cref{fig:eps_loc_scaling}) use \texttt{GC-50} ($\Delta_{\max}=39$), \texttt{SAT-40} ($\Delta_{\max}=14$), \texttt{NQ-20} ($\Delta_{\max}=75$), and \texttt{Sudoku-9x9} ($\Delta_{\max}=180$).}
  \label{tab:instance_diagnostics}
  \setlength{\tabcolsep}{4pt}
  \begin{tabular}{llS[table-format=6.0]S[table-format=3.0]S[table-format=1.2]}
    \toprule
    \textbf{Problem} & \textbf{Instance} & {$m$} & {$\Delta_{\max}$} & {$\tau$} \\
    \midrule
    \multicolumn{5}{l}{\emph{Static contractivity diagnostic instances (\Cref{fig:alpha_bar})}} \\
    Graph Col. & \texttt{GC-100} ($p{=}0.15$) & 2190 & 75 & 0.33 \\
    3-\ac{sat} & \texttt{SAT-100} ($\alpha_{\mathrm{SAT}}{=}3.0$) & 300 & 17 & 0.29 \\
    Sudoku & \texttt{Sudoku-9x9} & 7290 & 180 & 0.11 \\
    $n$-Queens & \texttt{NQ-50} (pairwise) & 203350 & 195 & 1.00 \\
    \midrule
    \multicolumn{5}{l}{\emph{Pilot-calibrated annealing instances (\Cref{sec:experiments})}} \\
    Graph Col. & \texttt{GC-planted-500} & 2487 & 33 & 0.33 \\
    3-\ac{sat} & \texttt{SAT-150-$\alpha$4.26} & 639 & 21 & 0.29 \\
    Sudoku & \texttt{Sudoku-9x9-g0.20} & 7290 & 180 & 0.11 \\
    $n$-Queens & \texttt{NQ-50} (pairwise) & 203350 & 195 & 1.00 \\
    \bottomrule
  \end{tabular}
\end{table}

\Cref{fig:alpha_bar} shows that $\bar{\alpha}(\beta)$ is a conservative worst-case certificate: all four instances exceed $\bar{\alpha}(\beta) = 1$ at $\beta \lesssim 0.03$, well below our annealing start $\beta_{\mathrm{start}} = 0.1$.
We therefore use $\bar{\alpha}(\beta)$ as a \emph{regime indicator}:
\begin{enumerate}[label=\textbf{Regime \Roman*:}, align=left, labelsep=0.4em, leftmargin=!, itemindent=0pt]
  \item $\bar{\alpha}(\beta) < 1$ (contractive), where \Cref{thm:main} certifies stationary bias bounds in $\mathcal{W}$.
  \item $\bar{\alpha}(\beta) \ge 1$ (non-contractive), where contraction certificates do not apply and we monitor one-step fidelity directly.
\end{enumerate}

\subsection{Empirical One-Step Distortion Diagnostic}
\label{sec:eps_loc_diag}

To measure approximation error directly across both regimes, we define the empirical one-step conditional distortion
\begin{equation}
\label{eq:eps_loc_def}
\varepsilon_{\mathrm{loc}}(i; x_{-i}) \coloneq \left\|\widetilde{P}_i(\cdot \mid x_{-i}; \beta) - P_i(\cdot \mid x_{-i}; \beta)\right\|_{\mathrm{TV}},
\end{equation}
where $P_i$ is computed exactly and $\widetilde{P}_i$ is estimated by Monte Carlo averaging over $R = 100$ independently drawn minibatches $S_k$.
For each fixed $\beta$, we run an exact Gibbs reference chain ($100$ burn-in sweeps, followed by $50$ contexts spaced every $10$ sweeps) and query $10$ random mutable sites per context ($500$ pairs per seed).
We summarize distortion by its empirical $95$th percentile $\varepsilon_{\mathrm{loc}}^{95}$ across those queried $(i; x_{-i})$ pairs.
To compare across heterogeneous variable degrees, we parameterize sweeps by a global minibatch fraction $k_{\mathrm{frac}} = k / \Delta_i$ and plot against the standardized proxy $k_{\mathrm{proxy}} \coloneq k_{\mathrm{frac}} \cdot \Delta_{\max}$.

\begin{figure*}[t]
  \centering
  \includegraphics[width=\textwidth]{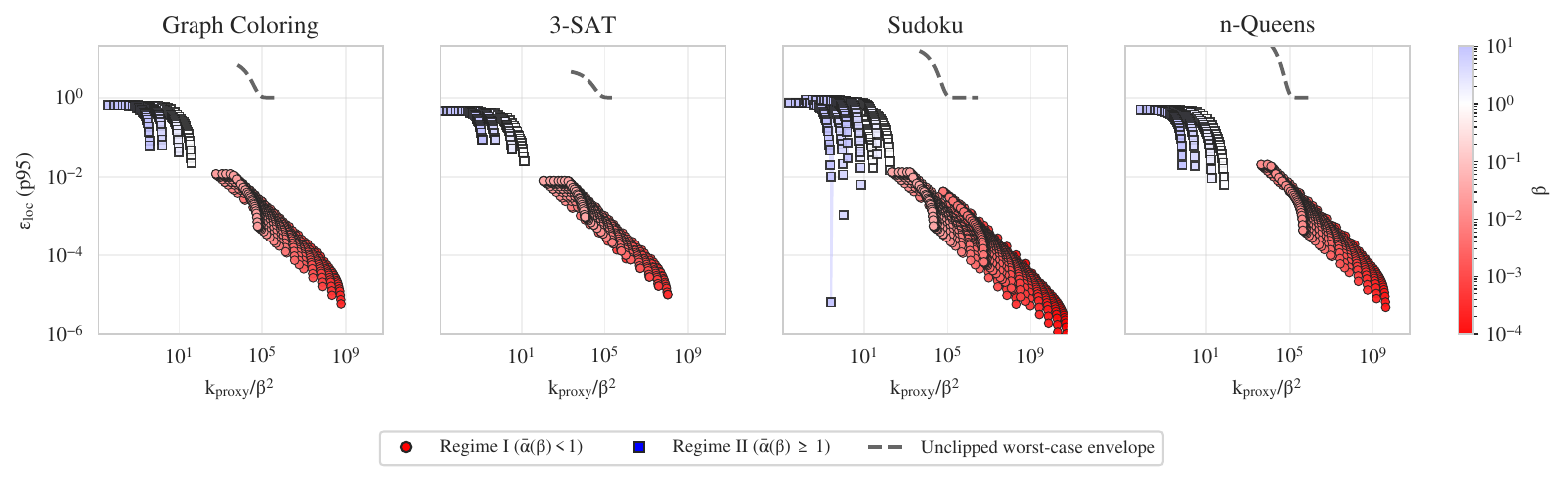}
  \caption{Fixed-$\beta$ one-step distortion $\varepsilon_{\mathrm{loc}}^{95}$ (95th percentile over $500$ exact-Gibbs context-site pairs, $R=100$ shared without-replacement minibatches) versus rescaled batch proxy $k_{\mathrm{proxy}}/\beta^2$ across four domains (\texttt{GC-50}, \texttt{SAT-40}, \texttt{Sudoku-9x9}, \texttt{NQ-20}). Circles denote Regime~I ($\bar{\alpha}(\beta)<1$), squares denote Regime~II ($\bar{\alpha}(\beta)\ge 1$), color encodes $\beta$ on a log scale, and the dashed curve shows the unclipped worst-case envelope $\max_\beta \inf_{u>0}[\tanh(\beta u)+\delta(u,k)]$ evaluated at $\Delta_{\max}$ and $\sigma_{\max}^2=0.25$ (which can exceed $1$). Curves collapse cleanly onto a $k_{\mathrm{proxy}}/\beta^2$ trend in Regime~I and fan out while saturating near $1$ in Regime~II (one isolated Sudoku point drops near $10^{-5}$ when queried contexts exhibit near-zero violation variance).}
  \label{fig:eps_loc_scaling}
\end{figure*}

\Cref{fig:eps_loc_scaling} confirms two qualitative predictions of \Cref{sec:twostageanalysis}.
First, $\varepsilon_{\mathrm{loc}}^{95}$ decreases monotonically with $k_{\mathrm{proxy}}$ and increases with $\beta$.
Second, plotting against $k_{\mathrm{proxy}}/\beta^2$ collapses Regime~I curves (circles) tightly across inverse temperatures and matches the variance-dominated $\beta^2$ scaling in \Cref{cor:beta_scaling}.
In Regime~II (squares), curves spread across one to two orders of magnitude and saturate near $\varepsilon_{\mathrm{loc}}^{95} \lesssim 1$; thus, small $k$ at high $\beta$ produces severe conditional distortion.

\subsection{Single-Switch Bang--Bang Annealing Schedule}
\label{sec:bangbang}

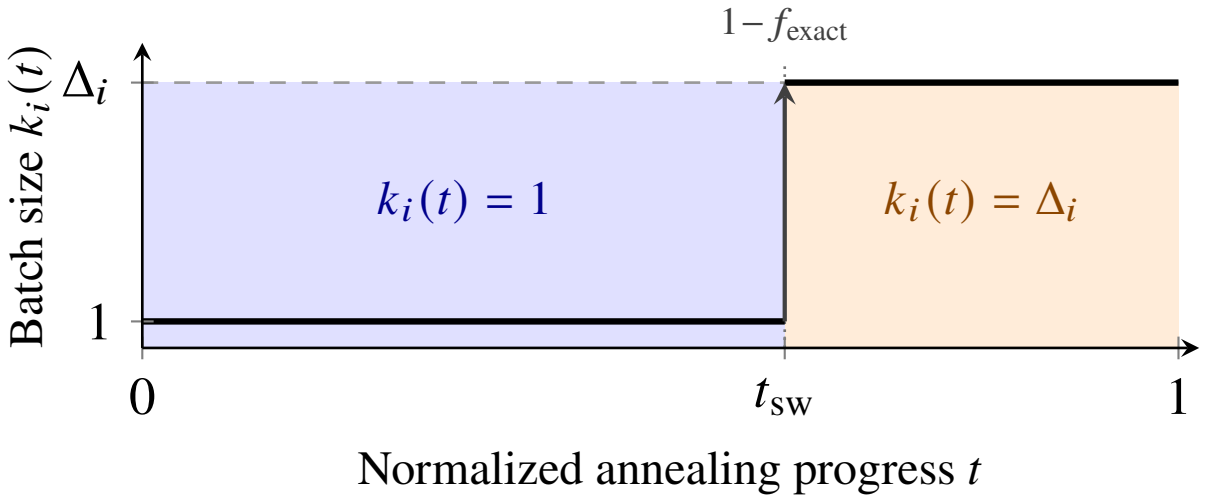
\begin{figure}[t]
  \centering
  \begin{tikzpicture}
    \pgfmathsetmacro{\tsw}{0.62}
    \begin{axis}[
      width=\columnwidth,
      height=3.6cm,
      axis lines=left,
      axis line style={line width=0.5pt},
      tick style={line width=0.4pt},
      xlabel={\footnotesize Normalized annealing progress $t$},
      ylabel={\footnotesize Batch size $k_i(t)$},
      ylabel style={yshift=-0.5em},
      ymin=0, ymax=11.5,
      xmin=0, xmax=1.02,
      xtick={0, \tsw, 1},
      xticklabels={$0$, $t_{\mathrm{sw}}$, $1$},
      ytick={1, 10},
      yticklabels={$1$, $\Delta_i$},
      clip=false,
      axis on top=true
    ]
      \fill[blue!12] (axis cs:0,0) rectangle (axis cs:\tsw,10);
      \fill[orange!15] (axis cs:\tsw,0) rectangle (axis cs:1,10);
      \draw[dashed, line width=0.5pt, black!40] (axis cs:0,10) -- (axis cs:1,10);
      \draw[densely dotted, line width=0.5pt, black!55] (axis cs:\tsw,0) -- (axis cs:\tsw,10.8);
      \draw[very thick, black] (axis cs:0,1) -- (axis cs:\tsw,1);
      \draw[very thick, black] (axis cs:\tsw,10) -- (axis cs:1,10);
      \draw[-stealth, thick, black!75] (axis cs:\tsw,1) -- (axis cs:\tsw,10);
      \node[font=\small, text=blue!55!black] at (axis cs:0.31, 5.5) {$k_i(t) = 1$};
      \node[font=\small, text=orange!55!black] at (axis cs:0.81, 5.5) {$k_i(t) = \Delta_i$};
      \node[anchor=south, font=\scriptsize, text=black!75] at (axis cs:\tsw, 10.8) {$1{-}f_{\mathrm{exact}}$};
    \end{axis}
  \end{tikzpicture}
  \caption{Single-switch bang--bang minibatch schedule during annealing. Updates use $k_i(t)=1$ during early exploration ($t < t_{\mathrm{sw}}$) and switch to exact evaluation $k_i(t)=\Delta_i$ for the final $f_{\mathrm{exact}}$ fraction of sweeps.}
  \label{fig:schedule}
\end{figure}

Low-$\beta$ updates tolerate tiny minibatches, whereas high-$\beta$ updates suffer severe softmax amplification.
We therefore allocate exact updates exclusively to late annealing sweeps via a single-switch \emph{bang--bang} policy (\Cref{fig:schedule}):
\begin{equation}
\label{eq:bangbang_schedule}
k_i(t) =
\begin{cases}
  1, & t < t_{\mathrm{sw}}, \\[2pt]
  \Delta_i, & t \ge t_{\mathrm{sw}},
\end{cases}
\qquad t_{\mathrm{sw}} \coloneq 1 - f_{\mathrm{exact}},
\end{equation}
where $t \in [0, 1]$ is normalized sweep progress and $\Delta_i$ is the degree of the updated site $i$.

To adapt $f_{\mathrm{exact}}$ to problem structure without per-instance tuning, we define the \emph{signal-density} proxy $\tau \coloneq s_{\max} / \Delta_{\max} \in (0, 1]$.
Here $s_{\max}$ is the maximum number of incident constraints a single variable assignment can simultaneously violate (computed analytically for pairwise and value-expanded encodings, and approximated over uniform all-$0$/all-$1$ contexts for 3-\ac{sat}).
Dense pairwise encodings (such as \texttt{NQ-50}) have $\tau = 1.0$, whereas value-expanded encodings with large domains (such as Sudoku, where only one of $9$ value constraints per peer can be active) have low $\tau = 1/9 \approx 0.11$.
Given a linear inverse-temperature schedule $0 < \beta_{\mathrm{start}} \le \beta(t) \le \beta_{\max}$, we set $\beta_{\mathrm{safe}} \coloneq \lambda_{\mathrm{safe}}\tau$ and compute
\begin{align}
\label{eq:f_exact}
f_{\mathrm{exact}} &= \operatorname{clip}_{[f_{\min},\,\mathrm{cap}(\tau)]}\!\left(b_0 \left(\frac{\beta_{\max}}{\beta_{\mathrm{safe}}}\right)^{\gamma}\right), \\
\label{eq:cap_tau}
\mathrm{cap}(\tau) &= \operatorname{clip}_{[c_{\min},\,c_{\max}]}\!\bigl(c_{\min} + (1 - c_{\min})(1 - \tau)\bigr),
\end{align}
where $\operatorname{clip}_{[a,b]}(z) \coloneq \min(b, \max(a, z))$ and the global schedule hyperparameters $(\lambda_{\mathrm{safe}},\allowbreak \gamma,\allowbreak b_0,\allowbreak f_{\min},\allowbreak c_{\min},\allowbreak c_{\max})$ are denoted \texttt{C}, \texttt{E}, \texttt{B}, \texttt{FLOOR}, \texttt{CAP\_MIN}, and $0.95$ in our code.
Instances with low signal density $\tau$ or cold targets $\beta_{\max}$ receive larger exact fractions $f_{\mathrm{exact}}$ (earlier $t_{\mathrm{sw}}$), whereas high-$\tau$ instances stay in the $k=1$ phase longer.

\begin{infobox}
\textbf{Practitioner Takeaway.}
Use tiny minibatches ($k=1$) early at low $\beta$, and reserve exact local evaluations ($k_i = \Delta_i$) for late, high-$\beta$ sweeps where softmax noise amplification peaks.
\end{infobox}

\section{Experiments}
\label{sec:experiments}

We empirically validate \ac{scs} in a controlled study answering three theory-driven questions.
First, how well does bang--bang \ac{scs} preserve exact Gibbs annealing quality while cutting constraint checks across $\beta_{\max}$?
Second, does late-stage compute allocation beat constant-minibatch and front-loaded controls (including a compute-matched constant-$k$ baseline)?
Third, do these behaviors generalize across multiple instances, sampling variants, and hyperparameter perturbations?
Our full codebase and raw logs are available via \Cref{app:code}.

\subsection{Experimental Setup and Evaluation Scope}
\label{sec:expsettings}

\paragraph{Scope of baselines.}
Exact single-site Gibbs (\textit{Exact}, $k_i = \Delta_i$) serves as our reference kernel because \ac{scs} approximates~\eqref{eq:gibbs_conditional}.
Alongside \textit{Exact} and bang--bang \ac{scs}, we evaluate six controlled schedule ablations (eight schedules total).
The reversed front-loaded control \textit{Compl-\ac{scs}} runs exact updates for $t < f_{\mathrm{exact}}$ and $k=1$ thereafter; it spends the same update check budget as \ac{scs} in reverse order.
The time-constant control \textit{Const-AvgK} sets $k_i = \mathrm{round}\bigl(1 + f_{\mathrm{exact}}(\Delta_i - 1)\bigr)$ at all $t$ to match \ac{scs}'s average per-update batch size.
Three fixed-batch controls (\textit{Const-\ac{scs}}) hold $k=1$, $k_i = \max(1, \lfloor 0.05\,\Delta_i \rfloor)$, or $k_i = \max(1, \lfloor 0.10\,\Delta_i \rfloor)$.
Finally, motivated by \Cref{cor:beta_scaling}, a parameter-free smooth quadratic ramp (\textit{$\beta^2$-\ac{scs}}) sets $k_i(t) = \lceil (\beta(t)/\beta_{\max})^2 \Delta_i \rceil$.

\paragraph{Instances, schedules, and compute accounting.}
Annealing runs use the four pilot-calibrated instances in \Cref{tab:instance_diagnostics} with the linear schedule $\beta(t) = \beta_{\mathrm{start}} + t(\beta_{\max} - \beta_{\mathrm{start}})$ ($\beta_{\mathrm{start}} = 0.1$) and calibrated sweep budgets:
\texttt{SAT-150-$\alpha$4.26} ($T = 1000$ sweeps, $\beta_{\max} \in \{1, 2, 5, 10, 20\}$),
\texttt{GC-planted-500} ($T = 200$, $\beta_{\max} \in \{1, 2, 5, 10\}$),
\texttt{Sudoku-9x9-g0.20} ($T = 50$, $\beta_{\max} \in \{1, 2, 4, 5, 10\}$), and
\texttt{NQ-50} ($T = 50$, $\beta_{\max} \in \{1, 2, 5, 10\}$).
Each configuration uses $50$ paired random seeds running $32$ parallel Markov chains on CPU inside a Debian Docker container (Dell PowerEdge T640) in PyTorch.
Bang--bang hyperparameters are fixed globally across all domains at $\lambda_{\mathrm{safe}} = 5$, $\gamma = 2$, $b_0 = 0.045$, $f_{\min} = 0.20$, $c_{\min} = 0.28$, and $c_{\max} = 0.95$.
Constraint checks count every predicate evaluation inside local-energy updates plus periodic full-energy logging evaluations (identical across methods), excluding random-number generation and index bookkeeping; \Cref{app:results} separately reports wall-clock runtimes.
All annealing runs sample minibatches without replacement (WOR) and share $S_k$ across candidates $d \in D_i$, whereas \Cref{sec:twostageanalysis} analyzes with-replacement sampling for simplicity; \Cref{app:results} ablates both choices on fixed-$\beta$ $\varepsilon_{\mathrm{loc}}^{95}$ runs.
Stationary bounds (\Cref{thm:main}) apply strictly at fixed $\beta$ in Regime~I, whereas all annealing runs operate in Regime~II as time-inhomogeneous optimization heuristics.

\paragraph{Metrics and statistical protocol.}
For each seed ($32$ parallel chains), we record two end-of-run metrics at sweep $T$: (a)~\emph{mean violations} across the $32$ chains (reported in all statistical tables), and (b)~\emph{best-of-$32$ violations} (minimum across the $32$ chains, shown in \Cref{fig:violationsres}).
Oracle efficiency is measured by \emph{constraint-check savings} $100\% \times (1 - \bar{C}_{\mathrm{sched}} / \bar{C}_{\mathrm{Exact}})$.
We compare \ac{scs} against \textit{Exact} separately per domain and $\beta_{\max}$ ($N_{\mathrm{seeds}} = 50$ paired seeds, avoiding cross-$\beta_{\max}$ pooling).
Each comparison reports two-sided paired Wilcoxon signed-rank $p$-values~\cite{wilcoxon}, matched-pairs rank-biserial correlation $r_{\mathrm{nz}}$ over non-zero difference pairs~\cite{kerby2014}, and $10{,}000$-resample paired percentile bootstrap $95\%$ confidence intervals for $\Delta V = \bar{V}_{\mathrm{SCS}} - \bar{V}_{\mathrm{Exact}}$.
We also test a variance-based \emph{quality-parity} (QP) criterion $|\Delta V| \le 2\max(\sigma_{\mathrm{chain,SCS}}, \sigma_{\mathrm{chain,Exact}})$, where $\sigma_{\mathrm{chain}}$ is the pooled per-chain standard deviation across all $50 \times 32 = 1{,}600$ chains (distinct from the smaller between-seed standard deviation of $32$-chain means).
Multi-schedule rankings use Friedman tests with Nemenyi critical difference at $\alpha_{\mathrm{sig}} = 0.05$~\cite{demsar2006}, and hyperparameter sensitivity uses Kruskal--Wallis tests~\cite{kruskal}.
To mitigate single-instance bias, we also run a five-instance check ($5$ independent random instances $\times$ $50$ seeds $= 250$ paired runs per domain) on \texttt{SAT-150-$\alpha$4.26} ($\beta_{\max}=20$), \texttt{GC-planted-500} ($\beta_{\max}=5$), and \texttt{Sudoku-9x9-g0.20} ($\beta_{\max}=4$).

\subsection{Empirical Results: Savings, Schedule Ablations, and Robustness}
\label{sec:expresults}

\begin{figure*}[t]
  \centering
  \subfloat[Best-of-32 final violations (lower is better, $0$ is conflict-free; boxplots pool paired runs across $\beta_{\max} \in \{1,2,5,10\}$).\label{fig:violationsres}]{\includegraphics[width=\textwidth]{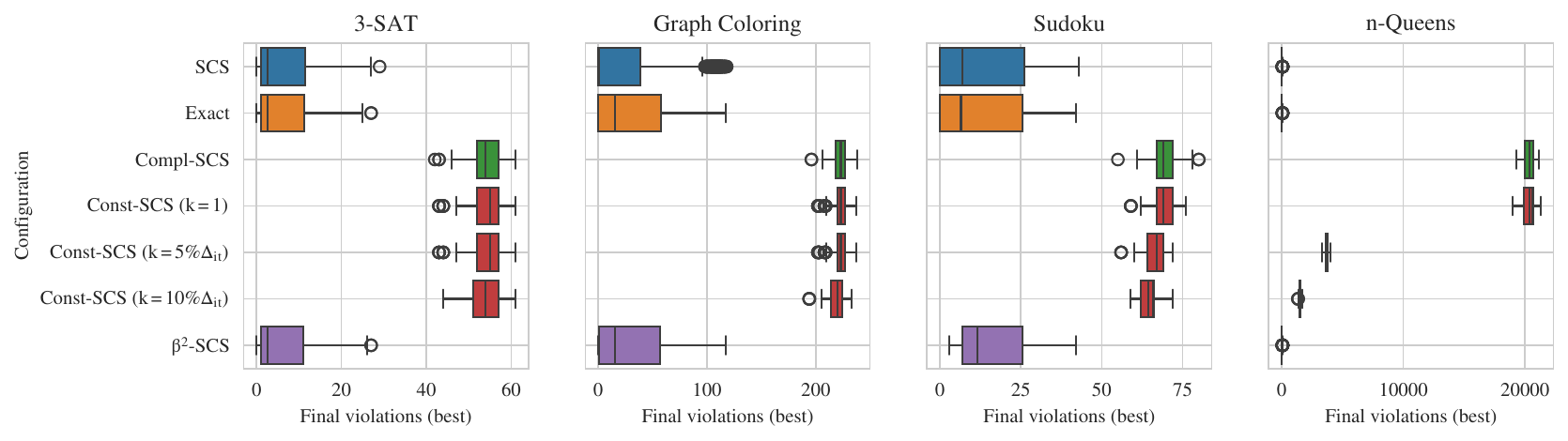}}\\
  \subfloat[Constraint-check savings relative to \textit{Exact} (higher is better, $100\%$ is the upper bound; shades progress from $\beta_{\max}=1$ light to $\beta_{\max}=10$ dark).\label{fig:checkres}]{\includegraphics[width=\textwidth]{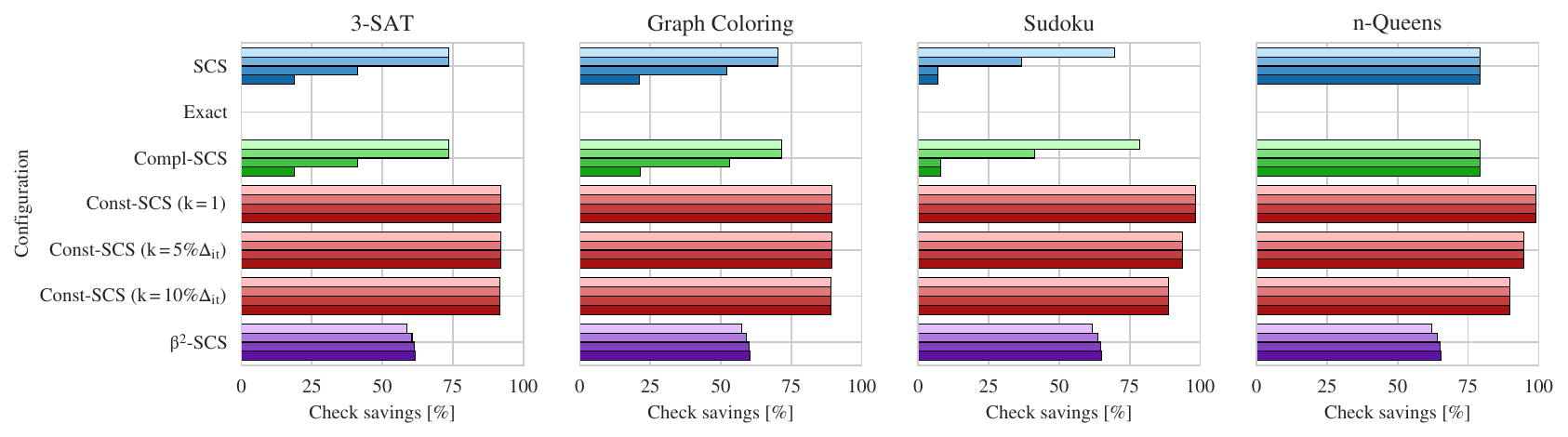}}
  \caption{Controlled annealing comparison across seven plotted schedule configurations (omitting \textit{Const-AvgK}, reported in \Cref{tab:rank}) on the four pilot-calibrated benchmarks (\texttt{SAT-150-$\alpha$4.26}, \texttt{GC-planted-500}, \texttt{Sudoku-9x9-g0.20}, and pairwise \texttt{NQ-50}) over $50$ paired seeds. Naive constant-minibatch schedules (\textit{Const-SCS}) and the reversed front-loaded control (\textit{Compl-SCS}) suffer severe violation blow-ups across every domain, whereas late-exact schedules (\textit{SCS} and \textit{$\beta^2$-SCS}) closely track \textit{Exact}. In panel~(b), \textit{SCS} bars average E1 and E3 runs whereas \textit{Compl-SCS} reflects E3 only (which logs fewer checkpoints on Sudoku and Graph Coloring); under matched E3 logging (\Cref{tab:rank}), \textit{SCS} and \textit{Compl-SCS} have identical check savings.}
  \label{fig:res}
\end{figure*}

\paragraph{Late-stage exactness is essential (confirming \Cref{cor:beta_scaling}).}
Late-exact schedules sharply outperform all other controls at $\beta_{\max} = 10$ (\Cref{fig:res}; \Cref{tab:rank} in \Cref{app:results}).
Constant-minibatch schedules (\textit{Const-\ac{scs}} at $k=1$, $5\%$, and $10\%$) achieve $89\%$--$99\%$ check savings (\Cref{fig:checkres}) but suffer \emph{catastrophic quality degradation} (\Cref{fig:violationsres}).
At $\beta_{\max} = 10$, always-$k{=}1$ leaves $69.9$ violations on 3-\ac{sat} (vs.\ $1.13$ for \textit{Exact}), $249.9$ on Graph Coloring (vs.\ $0.69$), $85.6$ on Sudoku (vs.\ $3.35$), and $22{,}477$ on $n$-Queens (vs.\ $0.006$).
The reversed front-loaded control \textit{Compl-\ac{scs}} spends the same update check budget as \ac{scs} in early sweeps and fails just as badly ($69.6$, $249.3$, $85.7$, and $22{,}443$ violations).
Similarly, \textit{Const-AvgK} spreads \ac{scs}'s average batch size uniformly across all sweeps yet still degrades sharply at $\beta_{\max}=10$ ($12.85$ on 3-\ac{sat}, $49.37$ on Graph Coloring, $15.46$ on Sudoku, and $619.16$ on $n$-Queens; \Cref{tab:rank}).
Thus, \emph{when} exactness is allocated matters far more than average batch size (\Cref{sec:twostageanalysis}).

\paragraph{Bang--bang \ac{scs} vs.\ smooth $\beta^2$-\ac{scs} and \textit{Exact}.}
Per-$\beta_{\max}$ head-to-head statistics ($50$ paired seeds per setting; \Cref{tab:stats} in \Cref{app:results}) show that bang--bang \ac{scs} passes $2\sigma$ quality parity in all $18/18$ tested (domain, $\beta_{\max}$) configurations:
\begin{itemize}[leftmargin=*]
  \item \textbf{\texttt{SAT-150-$\alpha$4.26}:} \ac{scs} is statistically indistinguishable from \textit{Exact} at $\beta_{\max} \in \{1, 2, 5\}$ ($p \ge 0.18$), matching \textit{Exact} at $\beta_{\max}=5$ ($2.10$ vs.\ $2.10$, $p=0.996$) with $41.2\%$ check savings. At $\beta_{\max}=10$, mean violations differ by $+0.05$ ($1.19$ vs.\ $1.13$, $18.9\%$ savings). At $\beta_{\max}=20$, $\mathrm{cap}(\tau)$ limits $f_{\mathrm{exact}}$ and introduces a $+0.51$ mean-violation gap ($1.68$ vs.\ $1.17$), while best-of-$32$ violations remain identical ($0.44$ vs.\ $0.44$).
  \item \textbf{\texttt{GC-planted-500}:} \ac{scs} saves $68.9\%$ of checks at $\beta_{\max} \in \{1, 2\}$ ($p \ge 0.06$), $51.2\%$ at $\beta_{\max}=5$ ($3.99$ vs.\ $3.65$, $\Delta V = +0.34$), and $20.7\%$ at $\beta_{\max}=10$ ($0.80$ vs.\ $0.69$; both methods reach $0.00$ best-of-$32$ violations on all $50$ seeds).
  \item \textbf{\texttt{Sudoku-9x9-g0.20}:} \ac{scs} is statistically indistinguishable from \textit{Exact} across all five $\beta_{\max}$ values ($p \ge 0.32$), saving $60.7\%$ at $\beta_{\max}=1$, $31.8\%$ at $\beta_{\max}=2$, and $6.1\%$ at $\beta_{\max} \ge 4$ where low signal density ($\tau=0.11$) triggers earlier switching to protect accuracy.
  \item \textbf{\texttt{NQ-50} (pairwise):} \ac{scs} saves $79.1\%$ of checks across all $\beta_{\max} \in \{1, 2, 5, 10\}$ with no significant quality difference ($p \ge 0.43$, $|r_{\mathrm{nz}}| \le 0.13$).
\end{itemize}
Reinvesting saved checks into extra sweeps (E2; \Cref{tab:compute-matched} in \Cref{app:results}) improves significantly over \textit{Exact} at matched or lower compute on \texttt{SAT-150-$\alpha$4.26} ($\beta_{\max}=5$, $0.73\times$ checks, $p=0.034$) and \texttt{GC-planted-500} ($\beta_{\max}=5$, $0.93\times$ checks, $p=0.011$).
Extra sweeps do not, however, eliminate the $+0.46$ cap-induced bias on 3-\ac{sat} at $\beta_{\max}=20$.
Comparing \ac{scs} against parameter-free \textit{$\beta^2$-\ac{scs}} reveals a clear trade-off (\Cref{fig:res}, \Cref{tab:rank}).
Because $\int_0^1 t^2\,\mathrm{d}t = 1/3$, \textit{$\beta^2$-\ac{scs}} maintains $60\%$--$65\%$ check savings across all $\beta_{\max}$ values.
Bang--bang \ac{scs} trades lower savings on low-$\tau$ domains for tighter fidelity to \textit{Exact} at $\beta_{\max}=10$ ($1.19$ vs.\ $1.95$ on 3-\ac{sat}, $0.80$ vs.\ $3.38$ on Graph Coloring, and $3.35$ vs.\ $12.06$ on Sudoku).
Across all eight schedules, Friedman--Nemenyi rankings place \textit{Exact} (mean rank $1.53$) and bang--bang \ac{scs} ($1.71$) within the critical difference ($\mathrm{CD} = 1.485$), ahead of \textit{$\beta^2$-\ac{scs}} ($2.76$) and \textit{Const-AvgK} ($4.00$).

\paragraph{Multi-instance robustness, ablations, and sensitivity.}
Across five independent random instances per domain ($250$ paired runs each; \Cref{tab:multiinstance}), \ac{scs} maintains $5/5$ quality parity on all three randomized families: \texttt{SAT-150-$\alpha$4.26} ($\beta_{\max}=20$: $1.71$ vs.\ $1.26$, $18.7\%$ savings), \texttt{GC-planted-500} ($\beta_{\max}=5$: $3.91$ vs.\ $3.61$, $51.2\%$ savings), and \texttt{Sudoku-9x9-g0.20} ($\beta_{\max}=4$: $5.99$ vs.\ $6.01$, $p=0.57$, $6.1\%$ savings).
In fixed-$\beta$ ablations (\Cref{app:results}), $\varepsilon_{\mathrm{loc}}^{95}$ correlates strongly and negatively with minibatch fraction $k/\Delta_i$ (Spearman $\rho_{\mathrm{S}} = -0.97$ on Graph Coloring, 3-\ac{sat}, and $n$-Queens; $\rho_{\mathrm{S}} \in [-0.96, -0.88]$ across \texttt{Sudoku-4x4}/\texttt{9x9}; all $p < 10^{-100}$).
Sampling without replacement lowers $\varepsilon_{\mathrm{loc}}^{95}$ by $14.1\%$--$27.6\%$ at $k/\Delta_i = 0.5$ relative to with-replacement sampling (\Cref{tab:wor-vs-wr}), while sharing $S_k$ across candidates differs by only $0.3\%$--$4.1\%$ from per-candidate sampling (\Cref{tab:per-candidate}).
Kruskal--Wallis tests over $b_0 \in \{0.03, 0.045, 0.06\}$ and $f_{\min} \in \{0.15, 0.20, 0.25\}$ detect no significant effect on final violations ($p \ge 0.499$, coefficient of variation $\le 0.002$; \Cref{tab:sensitivity}).
Monte Carlo variance of $\varepsilon_{\mathrm{loc}}^{95}$ also stays low for $\beta \ge 2$ (mean CoV $\le 1.6\%$; \Cref{tab:mc-stability}).

\begin{infobox}
\textbf{Empirical Takeaway.}
Shifting exact updates to high-$\beta$ sweeps is decisive: at $\beta_{\max}=10$, bang--bang \ac{scs} beats compute-matched constant-$k$ and front-loaded controls by $4\times$--$10^5\times$ in final violations.
It passes $2\sigma$ quality parity across all $18$ single-instance and $15$ multi-instance tests, trading high-$\beta$ savings for tighter exact-Gibbs fidelity than parameter-free $\beta^2$-\ac{scs}.
\end{infobox}

\section{Discussion and Limitations}
\label{sec:discussionandlimitations}

\paragraph{Separating local fidelity from global contraction.}
Our two-stage framework clarifies why minibatched Gibbs can work empirically well outside its formal stationary regime.
Because $\bar{\alpha}(\beta)$ sums worst-case pairwise influences $\tanh(\beta B_{i,j})$, it is encoding-dependent and conservative: all practical annealing runs operate in Regime~II ($\bar{\alpha}(\beta) \ge 1$), where \Cref{thm:main} does not certify stationary closeness.
Even so, the Stage~1 concentration and softmax-stability mechanism (\Cref{lem:bernstein,lem:softmax_stability}) still holds at every $\beta$.
It explains both the $k_{\mathrm{proxy}}/\beta^2$ collapse in Regime~I and the severe failure of constant-minibatch and front-loaded schedules at high $\beta$.
Domains with large variable degrees $\Delta_i$ and high signal density $\tau$ gain the largest relative check savings ($1 - k/\Delta_i$).
Larger candidate domains $|D_i|$ amplify \emph{absolute} predicate evaluations saved, though $|D_i|$ cancels in relative ratios.

\paragraph{Baseline scope and evaluation limitations.}
Three empirical boundaries warrant explicit emphasis.
First, we benchmark \ac{scs} solely against exact single-site Gibbs and internal schedule ablations, omitting exact auxiliary-variable minibatched Gibbs methods~\cite{desa2018,zhang2019} and specialized combinatorial local-search heuristics~\cite{minton1992_minconflicts,selman1994_walksat}.
Our study therefore evaluates \ac{scs} as an exact-Gibbs approximation, not as a standalone CSP solver.
Second, our annealing runs measure final violation counts; evaluating full distributional accuracy (such as marginal \ac{tv} or Wasserstein distance) at high $\beta$ remains future work.
Separately, \texttt{NQ-50} uses a pairwise non-attack binary encoding without row-cardinality constraints (\Cref{app:domainencodings}), which makes it an extreme-redundancy EBM stress test distinct from standard $n$-Queens solving.
Third, our bang--bang hyperparameters $(b_0, \lambda_{\mathrm{safe}}, \gamma, f_{\min}, c_{\min}, c_{\max})$ were calibrated empirically.
Although local sensitivity over $b_0$ and $f_{\min}$ is negligible, parameter-free smooth schedules such as $\beta^2$-\ac{scs} offer a simpler option when moderate high-$\beta$ violation increases are acceptable.

\paragraph{Constraint checks vs.\ wall-clock speed.}
In our sequential PyTorch CPU prototype (\Cref{fig:wall-clock}, \Cref{app:results}), constraint-check savings of $22.1\%$--$79.1\%$ yield smaller wall-clock speedups of $1.8\%$--$26.2\%$.
For example, $79.1\%$ check savings on \texttt{NQ-50} cut runtime by only $7.9\%$, while $52.4\%$ check savings on \texttt{GC-planted-500} reduce runtime by $1.8\%$.
On \texttt{GC-planted-500}, the $95\%$ bootstrap confidence interval crosses parity.
This gap stems from fixed Python and PyTorch tensor-indexing and random-permutation overheads relative to cheap indicator predicates.
Constraint-check savings therefore measure oracle complexity; proportional wall-clock speedups require either costly predicates (such as learned or neural energy factors) or low-overhead compiled kernels.

\paragraph{Theoretical conservativeness.}
\Cref{lem:bernstein} uses i.i.d.\ with-replacement concentration and a union bound over $|D_i|$, ignoring finite-population variance reduction under without-replacement sampling~\cite{bardenet} and shared violation patterns across candidates (\Cref{app:proofs}).
Tightening contraction certificates via state-dependent or block-Dobrushin influence bounds~\cite{rebeschini} remains open.

\section{Conclusion}
\label{sec:conclusion}

We introduced \ac{scs}, a plug-in Horvitz--Thompson minibatched Gibbs update for discrete violation-count \acp{ebm}, and analyzed its bias in two stages.
Stage~1 bounds worst-case one-step conditional \ac{tv} distortion unconditionally via Bernstein concentration and softmax stability.
Stage~2 lifts this local control to a stationary normalized-Wasserstein bias certificate under a computable Dobrushin proxy $\bar{\alpha}(\beta) < 1$, yielding a closed-form scaling law with quadratic $O(\beta^2)$ dependence in the variance-dominated regime.
Across four CSP benchmark families, six schedule ablations, and five-instance checks, allocating exact updates to late, high-$\beta$ sweeps proves necessary: constant-minibatch, front-loaded, and compute-matched constant-$k$ controls fail at high $\beta$, whereas bang--bang \ac{scs} cuts constraint checks by $6\%$--$79\%$ while maintaining quality parity with exact Gibbs.
Future work includes tighter state-dependent influence bounds, direct benchmarks against exact auxiliary-variable minibatched Gibbs samplers, and extensions to learned \acp{ebm} with costly factors where predicate evaluation dominates runtime.

\section*{Acknowledgments}
This work was supported by funding from KASTEL Security Research Labs, Karlsruhe, and the pilot program Core Informatics at KIT (KiKIT) of the Helmholtz Association (HGF).

\bibliographystyle{named}
\bibliography{ijcai26}

\clearpage
\appendix
\crefalias{section}{appendix}

\section{Reproducibility Package}
\label{app:code}

All source code, experiment configurations, notebooks, and raw result logs needed to reproduce our experiments and tables are available at \url{https://github.com/NicolasSchuler/scs-ijcai-26}.

\section{Distance and Overlap Definitions}
\label{app:definitions}

This appendix states the probability metrics and structural overlap proxies used in \Cref{sec:twostageanalysis,sec:diagnosticsandscheduling}.

\subsection{Normalized Hamming--Wasserstein Metric}
For probability distributions $p, q$ on a finite set $\mathcal{A}$, total variation distance is $\|p - q\|_{\mathrm{TV}} \coloneq \frac{1}{2} \sum_{a \in \mathcal{A}} |p(a) - q(a)|$.
Let $W_1$ denote the 1-Wasserstein distance on $\prod_{i=1}^n D_i$ induced by the Hamming metric $d_H(x, y) \coloneq \sum_{i=1}^n \mathbf{1}[x_i \neq y_i]$~\cite{villani2009,peyre}.
We define the normalized metric
\begin{equation}
\label{eq:W_norm}
\mathcal{W}(\mu, \nu) \coloneq \frac{1}{n} W_1(\mu, \nu).
\end{equation}
Because $\mathrm{diam}(d_H) = n$, coupling bounds imply $W_1(\mu, \nu) \le n \|\mu - \nu\|_{\mathrm{TV}}$, and hence
\begin{equation}
\label{eq:W_le_TV}
\mathcal{W}(\mu, \nu) \le \|\mu - \nu\|_{\mathrm{TV}}.
\end{equation}
Random-scan single-site Gibbs dynamics contract in $\mathcal{W}$ under Dobrushin conditions, whereas total variation does not generally contract in one step for single-site updates.

\subsection{Structural Overlap Proxies}
For descriptive diagnostics, we also consider the purely structural overlap indices
\begin{align}
\label{eq:alpha_struct}
\alpha_{\mathrm{struct}} &\coloneq \frac{1}{m} \max_i \sum_{j \neq i} B_{i, j}, \\
\label{eq:alpha_mass}
\alpha_{\mathrm{mass}} &\coloneq \max_i \sum_{j \neq i} B_{i, j},
\end{align}
which summarize constraint density but are not contraction parameters.
Since $\tanh(z) \le z$ for $z \ge 0$, they relate to $\bar{\alpha}(\beta)$ through
\begin{equation}
\label{eq:alpha_bridge}
\bar{\alpha}(\beta) \le \beta \max_i \sum_{j \neq i} B_{i, j} = \beta\,\alpha_{\mathrm{mass}} = \beta\,m\,\alpha_{\mathrm{struct}}.
\end{equation}

\section{Proofs and Theoretical Remarks}
\label{app:proofs}

We provide complete proofs of \Cref{lem:softmax_stability,lem:perturbation,cor:beta_scaling}, followed by tightening remarks and scope notes for \Cref{thm:main}.

\subsection{Proof of \texorpdfstring{\Cref{lem:softmax_stability}}{Lemma 2}}

\begin{proof}
Let $w_d \coloneq e^{-\beta E(d)}$, $\widetilde{w}_d \coloneq e^{-\beta \widetilde{E}(d)}$, and normalizers $Z \coloneq \sum_{d \in D_i} w_d$, $\widetilde{Z} \coloneq \sum_{d \in D_i} \widetilde{w}_d$, so $P(d) = w_d / Z$ and $\widetilde{P}(d) = \widetilde{w}_d / \widetilde{Z}$.
By hypothesis, $e^{-\beta u} w_d \le \widetilde{w}_d \le e^{\beta u} w_d$ for all $d \in D_i$.
Summing over $d$ yields $e^{-\beta u} Z \le \widetilde{Z} \le e^{\beta u} Z$, and hence the likelihood ratio satisfies
\begin{equation}
\label{eq:lr_bound}
e^{-2\beta u} \le \frac{\widetilde{P}(d)}{P(d)} \le e^{2\beta u} \qquad \text{for all } d \in D_i.
\end{equation}
Let $A \coloneq \{d \in D_i : \widetilde{P}(d) \ge P(d)\}$, $p \coloneq P(A)$, and $\widetilde{p} \coloneq \widetilde{P}(A)$, so that $\|\widetilde{P} - P\|_{\mathrm{TV}} = \widetilde{p} - p$.
Summing~\eqref{eq:lr_bound} over $A$ and $A^c$ gives $\widetilde{p} \le e^{2\beta u} p$ and $1 - \widetilde{p} \ge e^{-2\beta u}(1 - p)$, which rearrange to
\begin{equation}
\label{eq:tv_two_bounds}
\widetilde{p} - p \le (e^{2\beta u} - 1) p
\quad\text{and}\quad
\widetilde{p} - p \le (1 - e^{-2\beta u})(1 - p).
\end{equation}
Taking a convex combination of these two inequalities with weights $(e^{2\beta u} + 1)^{-1}$ and $e^{2\beta u}(e^{2\beta u} + 1)^{-1}$ yields
\begin{equation}
\label{eq:tv_tanh_final}
\|\widetilde{P} - P\|_{\mathrm{TV}}
\le \frac{e^{2\beta u} - 1}{e^{2\beta u} + 1}\bigl(p + (1 - p)\bigr)
= \tanh(\beta u). \qedhere
\end{equation}
\end{proof}

\subsection{Proof of \texorpdfstring{\Cref{lem:perturbation}}{Lemma 3}}

\begin{proof}
Fix any state $x \in \prod_{i=1}^n D_i$.
We couple one step $Y \sim K(x, \cdot)$ and $\widetilde{Y} \sim \widetilde{K}(x, \cdot)$ by drawing the same site $i \sim \mathrm{Unif}\{1, \dots, n\}$, setting $Y_{-i} = \widetilde{Y}_{-i} = x_{-i}$, and maximally coupling $Y_i \sim P_i(\cdot \mid x_{-i}; \beta)$ with $\widetilde{Y}_i \sim \widetilde{P}_i(\cdot \mid x_{-i}; \beta)$.
Under this coupling, $d_H(Y, \widetilde{Y}) = \mathbf{1}[Y_i \neq \widetilde{Y}_i]$, so by standard properties of $W_1$ on discrete spaces~\cite{villani2009,peyre},
\begin{equation}
\label{eq:kernel_locality}
\begin{split}
  &\mathcal{W}\bigl(K(x, \cdot), \widetilde{K}(x, \cdot)\bigr)
  \le \frac{1}{n} \mathbb{E}\bigl[d_H(Y, \widetilde{Y})\bigr] \\
  &\quad = \frac{1}{n^2} \sum_{i=1}^n \left\|\widetilde{P}_i(\cdot \mid x_{-i}; \beta) - P_i(\cdot \mid x_{-i}; \beta)\right\|_{\mathrm{TV}} \\
  &\quad \le \frac{1}{n} \max_{i} \left\|\widetilde{P}_i(\cdot \mid x_{-i}; \beta) - P_i(\cdot \mid x_{-i}; \beta)\right\|_{\mathrm{TV}}.
\end{split}
\end{equation}
Now assume $\bar{\alpha}(\beta) < 1$ so that~\eqref{eq:contract} holds with $\rho = 1 - (1 - \bar{\alpha}(\beta))/n < 1$.
Using stationarity $\pi = \pi K$ and $\widetilde{\pi} = \widetilde{\pi} \widetilde{K}$, the triangle inequality for $\mathcal{W}$, contraction~\eqref{eq:contract}, and coupling $\widetilde{\pi} K$ to $\widetilde{\pi} \widetilde{K}$ conditionally on $x \sim \widetilde{\pi}$ yields~\cite{Mitrophanov_2005,rudolf,rebeschini}:
\begin{equation}
\label{eq:perturb_triangle}
\begin{split}
  \mathcal{W}(\pi, \widetilde{\pi})
  &= \mathcal{W}(\pi K, \widetilde{\pi} \widetilde{K}) \\
  &\le \mathcal{W}(\pi K, \widetilde{\pi} K) + \mathcal{W}(\widetilde{\pi} K, \widetilde{\pi} \widetilde{K}) \\
  &\le \rho\,\mathcal{W}(\pi, \widetilde{\pi}) + \sup_x \mathcal{W}\bigl(K(x, \cdot), \widetilde{K}(x, \cdot)\bigr).
\end{split}
\end{equation}
Rearranging gives
\begin{equation}
\label{eq:perturb_general}
\mathcal{W}(\pi, \widetilde{\pi})
\le \frac{1}{1 - \rho} \sup_x \mathcal{W}\bigl(K(x, \cdot), \widetilde{K}(x, \cdot)\bigr).
\end{equation}
Substituting~\eqref{eq:kernel_locality} and $1 - \rho = (1 - \bar{\alpha}(\beta))/n$ cancels the factor $1/n$, producing~\eqref{eq:perturb_main}.
\end{proof}

\subsection{Proof of \texorpdfstring{\Cref{cor:beta_scaling}}{Corollary 1}}

\begin{proof}
Set $\eta^* \coloneq \varepsilon(1 - \bar{\alpha}(\beta)) \in (0, 1)$ and allocate half of the distortion budget~\eqref{eq:two_condition} to softmax stability and half to concentration failure.
Choosing $u^* \coloneq \eta^* / (2\beta)$ guarantees $\tanh(\beta u^*) \le \beta u^* = \eta^* / 2$ since $\tanh(z) \le z$ for all $z \ge 0$.
By~\eqref{eq:delta_max}, enforcing $\delta(u^*, k) \le \eta^* / 2$ holds whenever
\begin{equation}
\label{eq:cor_bern_step}
2 q_{\max} \exp\!\left[-\frac{k (u^* / \Delta_{\max})^2}{2 \sigma_{\max}^2 + \frac{2}{3}(u^* / \Delta_{\max})}\right] \le \frac{\eta^*}{2}.
\end{equation}
Taking logarithms and solving for $k$ yields
\begin{equation}
\label{eq:cor_k_u}
k \ge \left(\frac{2 \Delta_{\max}^2 \sigma_{\max}^2}{(u^*)^2} + \frac{2 \Delta_{\max}}{3 u^*}\right) \log\!\left(\frac{4 q_{\max}}{\eta^*}\right).
\end{equation}
Substituting $u^* = \eta^* / (2\beta)$ and $\eta^* = \varepsilon(1 - \bar{\alpha}(\beta))$ directly gives~\eqref{eq:scaling_bound}, so \Cref{thm:main} implies $\mathcal{W}(\pi, \widetilde{\pi}) \le \varepsilon$.
\end{proof}

\subsection{Tightening Remarks and Scope of \texorpdfstring{\Cref{thm:main}}{Theorem 1}}

\paragraph{Distinct incident violation patterns.}
The factor $|D_i|$ in \Cref{lem:bernstein} comes from a union bound over all candidate values.
Let $M_i(x_{-i}) \coloneq \bigl|\bigl\{(\mathbf{1}[c \text{ violated by }(x_{-i}, d)])_{c \in C_i} : d \in D_i\bigr\}\bigr|$ count distinct incident violation patterns.
Candidates with identical patterns receive identical estimates for every shared minibatch $S_k$ (\Cref{alg:scsupdate}), tightening $2|D_i|$ in~\eqref{eq:bernstein} to $2 M_i(x_{-i})$ for shared minibatches.

\paragraph{Sampling without replacement.}
When drawing $k \in \{1, \dots, \Delta_i\}$ constraints uniformly without replacement, Hoeffding's convex-order MGF dominance implies that~\eqref{eq:bernstein} (and hence \Cref{thm:main,cor:beta_scaling}) holds verbatim~\cite{boucheron,bardenet}.
Moreover, the sample violation rate enjoys finite-population variance reduction $(\Delta_i - k)/(\Delta_i - 1)$ for $\Delta_i \ge 2$ and becomes exact at $k = \Delta_i$.
Under capped updates $k_i = \min(k, \Delta_i)$, any site with $k \ge \Delta_i$ incurs zero distortion, so $k \ge \Delta_{\max}$ recovers exact Gibbs ($\mathcal{W}(\pi, \widetilde{\pi}) = 0$).

\paragraph{Scope of stationary guarantees.}
The stationary certificate in \Cref{thm:main} requires $\bar{\alpha}(\beta) < 1$ and therefore holds in a high-temperature regime.
\Cref{thm:main} does not guarantee stationary convergence when $\bar{\alpha}(\beta) \ge 1$ (as in all annealing runs of \Cref{sec:experiments}); however, the one-step distortion bound~\eqref{eq:global_tv_bound} still holds and motivates $\varepsilon_{\mathrm{loc}}^{95}$ as a regime-agnostic diagnostic.

\section{Implementation Notes and Extensions}
\label{app:remarks}

\paragraph{Isolated variables.}
If $\Delta_i = 0$, then $E_i(d; x_{-i}) \equiv 0$ for all $d \in D_i$ and the exact conditional is uniform; we skip minibatching and sample $X_i$ uniformly.

\paragraph{Extension to bounded weighted constraints.}
All theoretical statements extend to weighted energies $E(x) = \sum_{c \in C} w_c \mathbf{1}(c \text{ violated by } x)$ with weights $w_c \in [0, W]$.
Substituting $Y_c(d; x_{-i}) \coloneq w_c \mathbf{1}(c \text{ violated by } (x_{-i}, d))$ into~\eqref{eq:scs_estimator} yields the weighted overlap and variance proxies
\begin{align}
\label{eq:weighted_ext}
  B^{(w)}_{i, j} &\coloneq \sum_{c : \{i, j\} \subseteq \mathrm{scope}(c)} w_c, \\
  \sigma_{i,w}^2(x_{-i}) &\coloneq \max_{d \in D_i} \mathrm{Var}_{c \sim \mathrm{Unif}(C_i)}\bigl(Y_c(d; x_{-i})\bigr) \le \frac{W^2}{4}.
\end{align}
We then update $\sigma_{\max}^2$ to $\sigma_{\max,w}^2 \le W^2/4$ and scale Bernstein's boundedness term from $\frac{2}{3}(u/\Delta_i)$ to $\frac{2}{3}W(u/\Delta_i)$ (scaling the second term of~\eqref{eq:scaling_bound} by $W$).

\section{Domain Encodings}
\label{app:domainencodings}

\paragraph{Graph Coloring.}
Variables $X_v \in \{0, \dots, q-1\}$ encode vertex colors over $q = 3$ colors (stored as one-hot blocks of length $q$ and updated categorically per vertex).
Each edge $(u, v) \in \mathcal{E}$ and color $a \in \{0, \dots, q-1\}$ contributes a binary constraint $\neg(X_u = a \land X_v = a)$, giving $m = q|\mathcal{E}|$ constraints.
Static diagnostics (\texttt{GC-100}, \Cref{fig:alpha_bar}) use an Erd\H{o}s--R\'{e}nyi graph $G(100, 0.15)$ ($730$ edges, $m=2{,}190$), while $\varepsilon_{\mathrm{loc}}$ sweeps use \texttt{GC-50} ($G(50, 0.15)$).
Annealing and multi-instance runs use planted $3$-colorable graphs \texttt{GC-planted-500} ($n=500$, inter-class edge density $0.01$, $829$ edges, $m=2{,}487$).

\paragraph{Random 3-\ac{sat}.}
Binary variables $X_i \in \{0, 1\}$ encode Boolean assignments with one constraint per 3-literal clause $(l_1 \lor l_2 \lor l_3)$ at clause-to-variable ratio $\alpha_{\mathrm{SAT}} = m/n$.
Static diagnostics use \texttt{SAT-100} ($\alpha_{\mathrm{SAT}}=3.0$, $m=300$) and $\varepsilon_{\mathrm{loc}}$ sweeps use \texttt{SAT-40} ($\alpha_{\mathrm{SAT}}=3.0$).
Annealing and multi-instance runs use \texttt{SAT-150-$\alpha$4.26} ($n=150$, $m=639$, at the satisfiability phase transition).

\paragraph{Sudoku.}
A $9 \times 9$ grid uses $81$ Potts cell variables $X_{r, j} \in \{1, \dots, 9\}$ stored in one-hot form.
Each single-site Gibbs update samples one value for cell $(r, j)$ via categorical softmax, automatically enforcing unique cell occupancy.
We add a pairwise conflict constraint $\neg(X_u = d \land X_v = d)$ for each of the $810$ peer pairs $(u, v)$ sharing a row, column, or $3 \times 3$ box and each value $d \in \{1, \dots, 9\}$, giving $m = 810 \times 9 = 7{,}290$ constraints and $\Delta_i = 20 \times 9 = 180$ per cell ($\tau = 20/180 \approx 0.11$).
Given clues ($20\%$ in \texttt{Sudoku-9x9-g0.20}, leaving $n = 65$ mutable cells; $30\%$ default) are fixed at initialization and skipped during sweeps.

\paragraph{$n$-Queens (pairwise non-attack encoding).}
Binary variables $X_{r, j} \in \{0, 1\}$ indicate queen placement across $n = L^2$ cells on an $L \times L$ board ($L=50$ in \texttt{NQ-50}, $L=20$ in \texttt{NQ-20}).
We add a pairwise constraint $\neg(X_u \land X_v)$ for every cell pair $(u, v)$ sharing a row, column, or diagonal, giving $m = 2L\binom{L}{2} + 2\bigl(\binom{L}{2} + 2\binom{L}{3}\bigr) = 203{,}350$ constraints and $\Delta_{\max} = 4L - 5 = 195$ for $L=50$.
No row- or total-cardinality (``place $L$ queens'') constraint is included; the empty board therefore has energy $0$, so \texttt{NQ-50} serves as an extreme-redundancy ($\tau = 1.0$) binary EBM stress test rather than a full $n$-Queens solver benchmark.

\section{Extended Experimental Results}
\label{app:results}

This appendix presents complete tables and runtime diagnostics supporting the empirical findings in \Cref{sec:experiments,sec:discussionandlimitations}.

\subsection{Eight-Schedule Ablation and Friedman Rankings (E3)}

\begin{table*}[t]
  \centering
  \caption{Full eight-schedule ablation at $\beta_{\max} = 10$ ($N_{\mathrm{seeds}} = 50$ seeds per domain): mean final violations ($\downarrow$) and constraint-check savings ($\uparrow$) per domain, together with overall Friedman mean rank ($\downarrow$; Nemenyi critical difference $\mathrm{CD} = 1.485$ at $\alpha_{\mathrm{sig}} = 0.05$). Bold marks the best stochastic schedule per domain; \textit{Exact} and bang--bang \ac{scs} are statistically indistinguishable ($|\Delta\text{rank}| = 0.18 < \mathrm{CD}$). On 3-\ac{sat} ($\Delta_{\max}=21$) and Graph Col.\ ($\Delta_{\max}=33$), floor rounding $\max(1, \lfloor 0.05\,\Delta_i \rfloor) = 1$ makes \textit{Const-SCS} ($5\%$) coincide with $k=1$. E3 logs fewer intermediate energy checkpoints on Graph Col.\ ($4$ vs.\ $20$) and Sudoku ($1$ vs.\ $25$) than E1, slightly increasing relative check savings while yielding identical final trajectories.}
  \label{tab:rank}
  \setlength{\tabcolsep}{4pt}
  \begin{tabular}{lrrrrrrrrr}
    \toprule
    & \multicolumn{2}{c}{\textbf{3-\ac{sat}}} & \multicolumn{2}{c}{\textbf{Graph Col.}} & \multicolumn{2}{c}{\textbf{Sudoku}} & \multicolumn{2}{c}{\textbf{$n$-Queens}} & \textbf{Overall} \\
    \cmidrule(lr){2-3}\cmidrule(lr){4-5}\cmidrule(lr){6-7}\cmidrule(lr){8-9}
    \textbf{Schedule} & \textbf{Viol.\ ($\downarrow$)} & \textbf{Sav.\ (\%)} & \textbf{Viol.\ ($\downarrow$)} & \textbf{Sav.\ (\%)} & \textbf{Viol.\ ($\downarrow$)} & \textbf{Sav.\ (\%)} & \textbf{Viol.\ ($\downarrow$)} & \textbf{Sav.\ (\%)} & \textbf{Rank ($\downarrow$)} \\
    \midrule
    \textit{Exact} & $1.13$ & $0.0$ & $0.69$ & $0.0$ & $3.35$ & $0.0$ & $0.006$ & $0.0$ & $1.53$ \\
    \textit{SCS} (bang--bang) & $\mathbf{1.19}$ & $18.9$ & $\mathbf{0.80}$ & $21.5$ & $\mathbf{3.35}$ & $7.9$ & $\mathbf{0.006}$ & $79.1$ & $\mathbf{1.71}$ \\
    \textit{$\beta^2$-SCS} & $1.95$ & $61.8$ & $3.38$ & $60.3$ & $12.06$ & $64.9$ & $\mathbf{0.006}$ & $65.4$ & $2.76$ \\
    \textit{Const-AvgK} & $12.85$ & $18.6$ & $49.37$ & $21.0$ & $15.46$ & $7.7$ & $619.16$ & $79.1$ & $4.00$ \\
    \textit{Const-SCS} ($10\%$) & $69.71$ & $91.7$ & $248.58$ & $89.1$ & $78.67$ & $88.9$ & $1789.41$ & $89.9$ & $5.64$ \\
    \textit{Const-SCS} ($5\%$) & $69.93$ & $91.9$ & $249.88$ & $89.5$ & $82.19$ & $93.8$ & $4254.67$ & $94.8$ & $6.33$ \\
    \textit{Compl-SCS} (front) & $69.58$ & $18.9$ & $249.35$ & $21.5$ & $85.70$ & $7.9$ & $22442.94$ & $79.1$ & $6.99$ \\
    \textit{Const-SCS} ($k=1$) & $69.93$ & $91.9$ & $249.88$ & $89.5$ & $85.62$ & $98.2$ & $22476.67$ & $98.9$ & $7.05$ \\
    \bottomrule
  \end{tabular}
\end{table*}

\Cref{tab:rank} summarizes all eight schedules at $\beta_{\max} = 10$.
Per-domain Friedman ranks for \textit{Exact} vs.\ \ac{scs} are $1.33$ vs.\ $1.67$ (3-\ac{sat}), $1.31$ vs.\ $1.69$ (Graph Coloring), $1.50$ vs.\ $1.50$ (Sudoku), and $1.99$ vs.\ $1.99$ ($n$-Queens); every rank difference is far below the Nemenyi critical difference $\mathrm{CD} = 1.485$~\cite{demsar2006}.

\subsection{Per-\texorpdfstring{$\beta_{\max}$}{beta-max} Head-to-Head Comparison (E1)}

\begin{table*}[t]
  \centering
  \caption{Head-to-head comparison of bang--bang \ac{scs} vs.\ \textit{Exact} per domain and $\beta_{\max}$ ($N_{\mathrm{seeds}} = 50$ paired seeds per row; $32$ chains per seed). Viol.\ columns list mean $\pm$ between-seed standard deviation of $32$-chain average final violations ($\downarrow$); bold marks the lower mean when statistically significant ($p < 0.05$). $\Delta V$ reports paired mean difference with $95\%$ bootstrap confidence interval, $p$ is the two-sided Wilcoxon signed-rank $p$-value ($^{*}p<0.05$, $^{**}p<0.01$, $^{***}p<0.001$), and $r_{\mathrm{nz}}$ is matched-pairs rank-biserial correlation over non-zero pairs. Quality parity (QP) marks $|\Delta V| \le 2\max(\sigma_{\mathrm{chain,SCS}}, \sigma_{\mathrm{chain,Exact}})$ across all $1{,}600$ chains, and Sav.\ reports constraint-check savings ($\uparrow$). All $18/18$ configurations pass QP.}
  \label{tab:stats}
  \setlength{\tabcolsep}{4.5pt}
  \begin{tabular}{lrrrcrrcr}
    \toprule
    \textbf{Domain} & {$\boldsymbol{\beta_{\max}}$} & \textbf{SCS Viol.\ ($\downarrow$)} & \textbf{Exact Viol.\ ($\downarrow$)} & {$\boldsymbol{\Delta V}$ \textbf{[95\% CI]}} & {$\boldsymbol{p}$} & {$\boldsymbol{r_{\mathrm{nz}}}$} & \textbf{QP} & \textbf{Sav.\ (\%) ($\uparrow$)} \\
    \midrule
    \multirow{5}{*}{3-\ac{sat}}
      &  1 & $33.11 \pm 0.81$ & $33.14 \pm 0.99$ & $-0.03~[-0.42, +0.35]$ & $0.969$ & $-0.01$ & \checkmark & $73.5$ \\
      &  2 & $14.09 \pm 0.68$ & $13.88 \pm 0.66$ & $+0.21~[-0.04, +0.48]$ & $0.181$ & $+0.22$ & \checkmark & $73.5$ \\
      &  5 & $2.10 \pm 0.12$ & $2.10 \pm 0.15$ & $-0.00~[-0.06, +0.06]$ & $0.996$ & $+0.00$ & \checkmark & $41.2$ \\
      & 10 & $1.19 \pm 0.10$ & $\mathbf{1.13} \pm 0.07$ & $+0.05~[+0.02, +0.09]$ & $0.005^{**}$ & $+0.48$ & \checkmark & $18.9$ \\
      & 20 & $1.68 \pm 0.18$ & $\mathbf{1.17} \pm 0.09$ & $+0.51~[+0.46, +0.55]$ & $<0.001^{***}$ & $+1.00$ & \checkmark & $18.9$ \\
    \midrule
    \multirow{4}{*}{Graph Col.}
      &  1 & $129.04 \pm 2.11$ & $128.65 \pm 1.98$ & $+0.39~[-0.43, +1.21]$ & $0.401$ & $+0.14$ & \checkmark & $68.9$ \\
      &  2 & $52.56 \pm 1.16$ & $52.08 \pm 1.07$ & $+0.48~[+0.04, +0.93]$ & $0.062$ & $+0.30$ & \checkmark & $68.9$ \\
      &  5 & $3.99 \pm 0.38$ & $\mathbf{3.65} \pm 0.35$ & $+0.34~[+0.19, +0.47]$ & $<0.001^{***}$ & $+0.71$ & \checkmark & $51.2$ \\
      & 10 & $0.80 \pm 0.15$ & $\mathbf{0.69} \pm 0.15$ & $+0.11~[+0.05, +0.18]$ & $0.002^{**}$ & $+0.50$ & \checkmark & $20.7$ \\
    \midrule
    \multirow{5}{*}{Sudoku}
      &  1 & $47.00 \pm 0.86$ & $47.06 \pm 0.75$ & $-0.05~[-0.34, +0.23]$ & $0.609$ & $-0.08$ & \checkmark & $60.7$ \\
      &  2 & $27.84 \pm 0.69$ & $27.93 \pm 0.67$ & $-0.09~[-0.36, +0.18]$ & $0.584$ & $-0.09$ & \checkmark & $31.8$ \\
      &  4 & $6.19 \pm 0.44$ & $6.13 \pm 0.66$ & $+0.06~[-0.15, +0.27]$ & $0.492$ & $+0.12$ & \checkmark & $6.1$ \\
      &  5 & $3.98 \pm 0.33$ & $4.04 \pm 0.33$ & $-0.06~[-0.18, +0.07]$ & $0.322$ & $-0.16$ & \checkmark & $6.1$ \\
      & 10 & $3.35 \pm 0.33$ & $3.35 \pm 0.29$ & $-0.00~[-0.14, +0.12]$ & $0.915$ & $+0.02$ & \checkmark & $6.1$ \\
    \midrule
    \multirow{4}{*}{$n$-Queens}
      &  1 & $91.64 \pm 2.03$ & $91.25 \pm 2.69$ & $+0.39~[-0.43, +1.22]$ & $0.434$ & $+0.13$ & \checkmark & $79.1$ \\
      &  2 & $23.42 \pm 0.85$ & $23.53 \pm 0.79$ & $-0.11~[-0.44, +0.20]$ & $0.691$ & $-0.07$ & \checkmark & $79.1$ \\
      &  5 & $1.07 \pm 0.19$ & $1.05 \pm 0.18$ & $+0.02~[-0.05, +0.09]$ & $0.653$ & $+0.08$ & \checkmark & $79.1$ \\
      & 10 & $0.01 \pm 0.01$ & $0.01 \pm 0.01$ & $+0.00~[-0.01, +0.01]$ & $1.000$ & $+0.00$ & \checkmark & $79.1$ \\
    \bottomrule
  \end{tabular}
\end{table*}

\Cref{tab:stats} breaks down the E1 head-to-head comparison per $\beta_{\max}$ without cross-temperature pooling.
Across all $18$ configurations, \ac{scs} remains within the $2\sigma$ quality-parity band while reducing checks by $6.1\%$--$79.1\%$.
At high $\beta_{\max}$, both \textit{Exact} and \ac{scs} reach near-zero violations on \texttt{GC-planted-500} ($\beta_{\max}=10$, best-of-$32$ equals $0.00$ on all $50$ seeds for both) and \texttt{NQ-50} ($\beta_{\max} \in \{5, 10\}$, best-of-$32$ equals $0.00$ on all $50$ seeds for both).

\subsection{Compute-Matched Reinvestment (E2)}

\begin{table*}[t]
  \centering
  \caption{Compute-reinvestment comparison (E2 \ac{scs} with extended sweeps vs.\ E1 \textit{Exact}, $N_{\mathrm{seeds}} = 50$ paired seeds per row). Extended sweep budgets ($T = 1250$ for 3-\ac{sat}, $400$ for Graph Col., $55$ for Sudoku) were calibrated to match \textit{Exact} checks at the pilot operating points ($\beta_{\max}=10$ for 3-\ac{sat}, $5$ for Graph Col., $4$ for Sudoku). Check Ratio reports $\bar{C}_{\mathrm{E2}}/\bar{C}_{\mathrm{Exact}}$; bold highlights the lower mean violation ($\downarrow$) when significant ($^{*}p<0.05$, $^{**}p<0.01$, $^{***}p<0.001$).}
  \label{tab:compute-matched}
  \setlength{\tabcolsep}{3.5pt}
  \begin{tabular}{lrrrcrrr}
    \toprule
    \textbf{Domain} & {$\boldsymbol{\beta_{\max}}$} & \textbf{E2 SCS Viol.\ ($\downarrow$)} & \textbf{E1 Exact Viol.\ ($\downarrow$)} & {$\boldsymbol{\Delta V}$ \textbf{[95\% CI]}} & {$\boldsymbol{p}$} & {$\boldsymbol{r_{\mathrm{nz}}}$} & \textbf{Check Ratio ($\times$)} \\
    \midrule
    \multirow{5}{*}{3-\ac{sat}}
      &  1 & $33.06 \pm 0.98$ & $33.14 \pm 0.99$ & $-0.08~[-0.52, +0.34]$ & $0.818$ & $-0.04$ & $0.33$ \\
      &  2 & $13.86 \pm 0.66$ & $13.88 \pm 0.66$ & $-0.03~[-0.29, +0.25]$ & $0.837$ & $-0.03$ & $0.33$ \\
      &  5 & $\mathbf{2.03} \pm 0.13$ & $2.10 \pm 0.15$ & $-0.07~[-0.12, -0.01]$ & $0.034^{*}$ & $-0.36$ & $0.73$ \\
      & 10 & $1.12 \pm 0.08$ & $1.13 \pm 0.07$ & $-0.01~[-0.04, +0.02]$ & $0.199$ & $-0.23$ & $1.01$ \\
      & 20 & $1.63 \pm 0.18$ & $\mathbf{1.17} \pm 0.09$ & $+0.46~[+0.40, +0.52]$ & $<0.001^{***}$ & $+1.00$ & $1.01$ \\
    \midrule
    \multirow{4}{*}{Graph Col.}
      &  1 & $128.75 \pm 1.72$ & $128.65 \pm 1.98$ & $+0.10~[-0.59, +0.77]$ & $0.630$ & $+0.08$ & $0.57$ \\
      &  2 & $52.05 \pm 1.41$ & $52.08 \pm 1.07$ & $-0.03~[-0.56, +0.53]$ & $0.615$ & $-0.08$ & $0.57$ \\
      &  5 & $\mathbf{3.47} \pm 0.31$ & $3.65 \pm 0.35$ & $-0.18~[-0.32, -0.05]$ & $0.011^{*}$ & $-0.42$ & $0.93$ \\
      & 10 & $\mathbf{0.40} \pm 0.10$ & $0.69 \pm 0.15$ & $-0.29~[-0.34, -0.24]$ & $<0.001^{***}$ & $-0.98$ & $1.54$ \\
    \midrule
    \multirow{5}{*}{Sudoku}
      &  1 & $47.10 \pm 0.99$ & $47.06 \pm 0.75$ & $+0.04~[-0.23, +0.32]$ & $0.784$ & $+0.04$ & $0.44$ \\
      &  2 & $27.93 \pm 0.67$ & $27.93 \pm 0.67$ & $-0.00~[-0.27, +0.26]$ & $0.885$ & $-0.02$ & $0.76$ \\
      &  4 & $\mathbf{5.90} \pm 0.49$ & $6.13 \pm 0.66$ & $-0.23~[-0.45, -0.02]$ & $0.035^{*}$ & $-0.34$ & $1.03$ \\
      &  5 & $\mathbf{3.75} \pm 0.34$ & $4.04 \pm 0.33$ & $-0.29~[-0.43, -0.15]$ & $<0.001^{***}$ & $-0.56$ & $1.03$ \\
      & 10 & $\mathbf{3.18} \pm 0.27$ & $3.35 \pm 0.29$ & $-0.18~[-0.28, -0.07]$ & $0.003^{**}$ & $-0.49$ & $1.03$ \\
    \bottomrule
  \end{tabular}
\end{table*}

\Cref{tab:compute-matched} evaluates reinvesting saved constraint checks into additional sweeps (excluding \texttt{NQ-50}, whose $79\%$ savings would require nearly $5\times$ more sweeps).
At matched or lower check counts, E2 \ac{scs} improves significantly over E1 \textit{Exact} on \texttt{SAT-150-$\alpha$4.26} ($\beta_{\max}=5$, $0.73\times$ checks, $p=0.034$) and \texttt{GC-planted-500} ($\beta_{\max}=5$, $0.93\times$ checks, $p=0.011$), and matches \textit{Exact} on 3-\ac{sat} at $\beta_{\max}=10$ ($1.01\times$, $p=0.199$).
For Sudoku ($\beta_{\max} \ge 4$), the $55$-sweep schedule uses $3\%$ more checks than \textit{Exact} ($1.03\times$) and yields small gains ($-0.18$ to $-0.29$ violations).
In Graph Coloring at $\beta_{\max}=10$, the fixed $400$-sweep run exceeds \textit{Exact} ($1.54\times$) because \ac{scs} saves fewer checks at $\beta_{\max}=10$ than at $\beta_{\max}=5$.
Finally, on 3-\ac{sat} at $\beta_{\max}=20$, extra sweeps do not eliminate the $+0.46$ cap-induced bias.

\subsection{Multi-Instance Robustness (E5)}

\begin{table*}[t]
  \centering
  \caption{Multi-instance robustness across five independently generated instances per domain ($50$ seeds each, $N = 250$ paired runs per domain). Mean $\pm$ SD reports final-sweep $32$-chain average violations ($\downarrow$, pooling across seeds and instances), with bold marking the lower mean when statistically significant ($p < 0.05$); QP reports the number of instances passing the per-chain $2\sigma$ quality-parity criterion; Sav.\ reports mean constraint-check savings ($\uparrow$).}
  \label{tab:multiinstance}
  \setlength{\tabcolsep}{4.5pt}
  \begin{tabular}{lrrrcrrcr}
    \toprule
    \textbf{Domain} & {$\boldsymbol{\beta_{\max}}$} & \textbf{SCS Viol.\ ($\downarrow$)} & \textbf{Exact Viol.\ ($\downarrow$)} & {$\boldsymbol{\Delta V}$ \textbf{[95\% CI]}} & {$\boldsymbol{p}$} & {$\boldsymbol{r_{\mathrm{nz}}}$} & \textbf{QP} & \textbf{Sav.\ (\%) ($\uparrow$)} \\
    \midrule
    3-\ac{sat} & 20 & $1.71 \pm 0.75$ & $\mathbf{1.26} \pm 0.69$ & $+0.45~[+0.42, +0.48]$ & $<0.001^{***}$ & $+1.00$ & 5/5 & $18.7$ \\
    Graph Col. & 5 & $3.91 \pm 0.49$ & $\mathbf{3.61} \pm 0.45$ & $+0.30~[+0.23, +0.36]$ & $<0.001^{***}$ & $+0.59$ & 5/5 & $51.2$ \\
    Sudoku & 4 & $5.99 \pm 0.71$ & $6.01 \pm 0.73$ & $-0.03~[-0.12, +0.06]$ & $0.574$ & $-0.04$ & 5/5 & $6.1$ \\
    \bottomrule
  \end{tabular}
\end{table*}

\Cref{tab:multiinstance} confirms that the single-instance E1 trends generalize across five independent instances per randomized domain, achieving $5/5$ quality parity in all three families.

\subsection{Sampling Strategy Ablations}

We ablate two implementation choices on fixed-$\beta$ $\varepsilon_{\mathrm{loc}}^{95}$ runs (\texttt{GC-50}, \texttt{SAT-40}, \texttt{NQ-20}, and \texttt{Sudoku-4x4}/\texttt{9x9}, averaged across $\beta \in \{1, 2, 5, 10\}$) at $k/\Delta_i = 0.5$.
Specifically, we compare without-replacement versus with-replacement sampling, and shared versus per-candidate minibatches.

\begin{table}[t]
  \centering
  \caption{WOR vs.\ WR sampling ablation at $k/\Delta_i = 0.5$ ($\varepsilon_{\mathrm{loc}}^{95}$, $\downarrow$). WR increases distortion by $14.1\%$--$27.6\%$, reflecting tighter finite-population concentration under WOR.}
  \label{tab:wor-vs-wr}
  \begin{tabular}{lrrr}
    \toprule
    \textbf{Domain} & \textbf{WOR ($\downarrow$)} & \textbf{WR ($\downarrow$)} & {$\boldsymbol{\Delta\varepsilon}$ \textbf{(\%)}} \\
    \midrule
    Graph Col. & $\mathbf{0.326}$ & $0.379$ & $+16.2$ \\
    $n$-Queens & $\mathbf{0.195}$ & $0.243$ & $+24.8$ \\
    3-\ac{sat} & $\mathbf{0.228}$ & $0.260$ & $+14.1$ \\
    Sudoku & $\mathbf{0.363}$ & $0.463$ & $+27.6$ \\
    \bottomrule
  \end{tabular}
\end{table}

\Cref{tab:wor-vs-wr} shows that sampling without replacement consistently lowers $\varepsilon_{\mathrm{loc}}^{95}$ at $k/\Delta_i = 0.5$ ($14.1\%$--$27.6\%$ below WR).
At $k/\Delta_i = 0.1$, differences shrink below $0.5\%$, so we adopt WOR as our default.

\begin{table}[t]
  \centering
  \caption{Shared vs.\ per-candidate minibatch ablation at $k/\Delta_i = 0.5$ ($\varepsilon_{\mathrm{loc}}^{95}$, $\downarrow$). Differences remain small ($0.3\%$--$4.1\%$), which supports the cheaper shared-minibatch default.}
  \label{tab:per-candidate}
  \begin{tabular}{lrrr}
    \toprule
    \textbf{Domain} & \textbf{Shared ($\downarrow$)} & \textbf{Per-cand.\ ($\downarrow$)} & {$\boldsymbol{\Delta\varepsilon}$ \textbf{(\%)}} \\
    \midrule
    Graph Col. & $0.326$ & $\mathbf{0.313}$ & $-4.1$ \\
    $n$-Queens & $0.195$ & $\mathbf{0.194}$ & $-0.3$ \\
    3-\ac{sat} & $0.228$ & $\mathbf{0.224}$ & $-1.7$ \\
    Sudoku & $0.363$ & $\mathbf{0.360}$ & $-0.7$ \\
    \bottomrule
  \end{tabular}
\end{table}

\Cref{tab:per-candidate} confirms that sharing a single minibatch across candidates $d \in D_i$ raises $\varepsilon_{\mathrm{loc}}^{95}$ by at most $4.1\%$ compared with drawing $|D_i|$ separate minibatches, while cutting sampling overhead by a factor of $|D_i|$.

\subsection{Hyperparameter Sensitivity and Diagnostic Stability}

\begin{table}[t]
  \centering
  \caption{Schedule hyperparameter sensitivity (E4, pooled across each domain's $\beta_{\max}$ grid): Kruskal--Wallis $H$ statistic, $p$-value, and coefficient of variation (CoV) of mean final violations across $b_0 \in \{0.03, 0.045, 0.06\}$ and $f_{\min} \in \{0.15, 0.20, 0.25\}$. Neither parameter significantly alters final violations ($p \ge 0.499$, $\mathrm{CoV} \le 0.002$).}
  \label{tab:sensitivity}
  \begin{tabular}{llrrr}
    \toprule
    \textbf{Domain} & \textbf{Param} & {$\boldsymbol{H}$} & {$\boldsymbol{p}$} & \textbf{CoV ($\downarrow$)} \\
    \midrule
    \multirow{2}{*}{3-\ac{sat}} & $b_0$ & $0.185$ & $0.912$ & $0.001$ \\
      & $f_{\min}$ & $0.029$ & $0.986$ & $0.002$ \\
    \midrule
    \multirow{2}{*}{Graph Col.} & $b_0$ & $1.388$ & $0.499$ & $0.002$ \\
      & $f_{\min}$ & $0.011$ & $0.994$ & $0.001$ \\
    \midrule
    \multirow{2}{*}{Sudoku} & $b_0$ & $0.003$ & $0.998$ & $0.001$ \\
      & $f_{\min}$ & $<0.001$ & $>0.999$ & $<0.001$ \\
    \bottomrule
  \end{tabular}
\end{table}

\Cref{tab:sensitivity} reports schedule sensitivity on the E4 runs, pooled across each domain's $\beta_{\max}$ grid.
Varying $b_0 \in \{0.03,\allowbreak 0.045,\allowbreak 0.06\}$ ($\pm 33\%$) or $f_{\min} \in \{0.15,\allowbreak 0.20,\allowbreak 0.25\}$ ($\pm 25\%$) produces no significant change in final violations ($p \ge 0.499$, $\mathrm{CoV} \le 0.002$).
Note that floor and cap clipping in~\eqref{eq:f_exact} leaves $t_{\mathrm{sw}}$ invariant outside active transition temperatures (e.g., $\beta_{\max} \ge 4$ on Sudoku and $\beta_{\max} \ge 10$ on 3-\ac{sat}).

\begin{table}[t]
  \centering
  \caption{Monte Carlo stability of $\varepsilon_{\mathrm{loc}}^{95}$ across minibatch counts $R \in \{25, 50, 100, 200\}$ and inverse temperatures $\beta \in \{1, 2, 5, 10\}$ (aggregated over $k/\Delta_i \in \{0.02, 0.05, 0.10, 0.20\}$, $20$ cached exact-Gibbs contexts $\times$ $5$ sites, and $3$ variable-selection seeds). Entries report mean (max) coefficient of variation (\%) across seeds ($\downarrow$); stability improves sharply for $\beta \ge 2$.}
  \label{tab:mc-stability}
  \setlength{\tabcolsep}{4pt}
  \begin{tabular}{rrrrr}
    \toprule
    & \multicolumn{4}{c}{\textbf{Monte Carlo minibatches} $\boldsymbol{R}$} \\
    \cmidrule(lr){2-5}
    {$\boldsymbol{\beta}$} & \textbf{25} & \textbf{50} & \textbf{100} & \textbf{200} \\
    \midrule
    $1$ & $4.3~(12.9)$ & $3.9~(12.7)$ & $3.7~(12.6)$ & $\mathbf{3.4}~(12.4)$ \\
    $2$ & $1.6~(3.7)$ & $1.3~(3.2)$ & $1.2~(3.0)$ & $\mathbf{1.1}~(2.8)$ \\
    $5$ & $1.0~(2.7)$ & $0.8~(2.5)$ & $0.8~(2.4)$ & $\mathbf{0.7}~(2.4)$ \\
    $10$ & $1.1~(2.6)$ & $0.9~(2.5)$ & $0.9~(2.9)$ & $\mathbf{0.8}~(3.4)$ \\
    \bottomrule
  \end{tabular}
\end{table}

\Cref{tab:mc-stability} quantifies the Monte Carlo estimation variance of $\varepsilon_{\mathrm{loc}}^{95}$ across $R \in \{25, 50, 100, 200\}$ minibatches.
For $\beta \ge 2$, the mean coefficient of variation stays at or below $1.6\%$ (worst-case at most $3.7\%$); at $\beta = 1$, variance can reach $12.9\%$ at small $k$-fractions, so $R = 50$--$100$ provides a reliable default.

\subsection{Wall-Clock Time vs.\ Constraint Checks}

\begin{figure}[t]
  \centering
  \includegraphics[width=0.92\columnwidth]{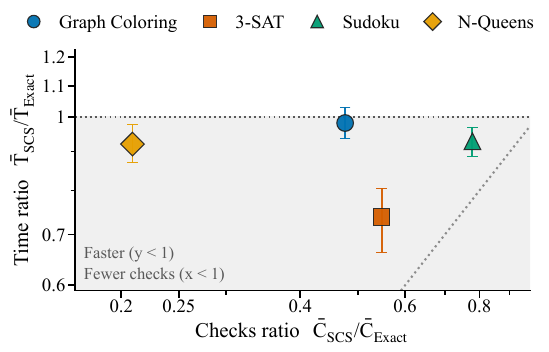}
  \caption{Wall-clock time ratio ($\bar{T}_{\mathrm{SCS}}/\bar{T}_{\mathrm{Exact}}$) vs.\ constraint-check ratio ($\bar{C}_{\mathrm{SCS}}/\bar{C}_{\mathrm{Exact}}$) across E1 runs (aggregated over $\beta_{\max}$, $50$ seeds per setting). Vertical error bars show $95\%$ paired bootstrap confidence intervals (CIs), the dashed horizontal line marks runtime parity ($y=1$), and the dotted diagonal marks proportional speedup ($y=x$). Lower x-values indicate fewer constraint checks. In this sequential PyTorch CPU prototype, sampling and indexing overhead attenuate wall-clock speedups ($1.8\%$--$26.2\%$) relative to oracle check reductions ($22.1\%$--$79.1\%$).}
  \label{fig:wall-clock}
\end{figure}

\Cref{fig:wall-clock} compares CPU wall-clock runtimes against constraint-check counts in PyTorch.
Averaged across E1 runs, check ratios of $0.548$ (3-\ac{sat}), $0.476$ (Graph Coloring), $0.779$ (Sudoku), and $0.209$ ($n$-Queens) yield wall-clock time ratios of $0.738$, $0.982$, $0.929$, and $0.921$, respectively.
Although \ac{scs} speeds up execution on three of four domains (reaching $26.2\%$ on 3-\ac{sat}), fixed PyTorch sampling and indexing overheads dominate cheap binary indicators on Graph Coloring and $n$-Queens.

\end{document}